\documentclass[lettersize,journal]{IEEEtran}
\usepackage{amsmath,amsfonts}
\usepackage{array}
\usepackage[caption=false,font=footnotesize,labelfont=rm,textfont=rm]{subfig}
\usepackage{textcomp}
\usepackage{stfloats}
\usepackage{url}
\usepackage{verbatim}
\usepackage{graphicx}
\usepackage{cite}
\usepackage{booktabs}
\usepackage{multirow}
\usepackage{color}
\usepackage{pifont}
\usepackage{makecell}

\usepackage[linesnumbered,ruled,vlined]{algorithm2e}
\usepackage{algpseudocode}  
\usepackage{colortbl}
\usepackage[dvipsnames, svgnames, x11names]{xcolor}
\usepackage[colorlinks=true,linkcolor=red,citecolor=blue,urlcolor=magenta]{hyperref}
\definecolor{LightCyan}{rgb}{0.88,1,1}
\begin{document}

\title{IRST-Agent: From Visual Perception to Interactive Cognition of Infrared Small Targets} 

\author{Yimin Fu\textsuperscript{$\dagger$}, Songbo Wang\textsuperscript{$\dagger$}, Baicheng Pan, Shangke Ouyang, Zhunga Liu, Michael K. Ng
\thanks{
\textit{(Corresponding authors: Michael K. Ng; Zhunga Liu.)}

Yimin Fu, Baicheng Pan, Shangke Ouyang, and Michael K. Ng are with the Department of Mathematics, Hong Kong Baptist University, Hong Kong, China (e-mail: fuyimin@hkbu.edu.hk; baichengpan@life.hkbu.edu.hk; 25480081@life.hkbu.edu.hk; michael-ng@hkbu.edu.hk).

Songbo Wang and Zhunga Liu are with the School of Automation, Northwestern Polytechnical University, Xi'an, 710072, China (e-mail: wangsongbo@mail.nwpu.edu.cn; liuzhunga@nwpu.edu.cn).

$\dagger$ The first two authors contributed equally to this work. 
}}

\markboth{Manuscript Under Review}%
{Shell \MakeLowercase{\textit{et al.}}: A Sample Article Using IEEEtran.cls for IEEE Journals}
\maketitle

\begin{abstract}
Infrared small target detection (IRSTD) aims to accurately identify targets embedded in complex backgrounds from infrared images.
However, existing IRSTD methods typically remain confined to perceiving target locations and morphology from visual inputs, with limited capability for semantic interpretation of the detected targets.
Moreover, current perception paradigms generally follow a static output formulation, but fail to support adaptive analysis and reasoning in response to diverse task requirements.
To overcome these problems, we propose IRST-Agent, a novel agentic framework that extends conventional visual perception toward interactive cognition of infrared small targets.
Specifically, IRST-Agent employs a joint perception module to provide reliable visual-linguistic observations that support reasoning and planning by a pretrained large language model (LLM) controller and subsequent action execution.
First, we adopt a structured reference generation strategy to enrich existing IRSTD datasets with concise captions concerning target attributes and background context.
Building upon this, we design a reciprocal multi-task learning scheme to facilitate coordinated training of the detection and captioning branches for joint perception of infrared small targets.
Moreover, a deformable spatio-temporal attention mechanism is introduced to further enhance target–background discriminability through adaptive aggregation of target-discriminative information.
At inference time, task-adaptive interpretation and analysis of the targets can be conducted through interactive user instructions, enabling deeper cognition beyond static perception.
Extensive experiments demonstrate that the proposed agentic framework achieves leading performance on both detection and captioning tasks, while effectively enabling interactive cognition of the detected targets under diverse task requirements.
The code will be released at \url{https://github.com/fuyimin96/IRST-Agent} upon acceptance.
\end{abstract}  


\section{Introduction}
\IEEEPARstart{I}{nfrared} small target detection (IRSTD)~\cite{zhao2022single,kou2023infrared,kumar2025small} has received sustained attention owing to the all-day and all-weather sensing capability of infrared imaging, with widespread applications across diverse fields.
Compared with general objects in natural images, infrared small targets captured at long imaging distances typically exhibit indistinct appearance cues and low signal-to-noise ratios against complex backgrounds~\cite{deng2018multiscale}, making their accurate detection particularly challenging.
In response, current research in IRSTD has primarily focused on accurately capturing the locations and morphology of small targets from input infrared images, and has progressively evolved from model-driven paradigms~\cite{Tophat, MPCM, MSLSTIPT,IPI} to data-driven paradigms~\cite{ACMNet, DNANet, UIUNet}.

\begin{figure}[]
\centering 
\includegraphics[width=0.5\textwidth]{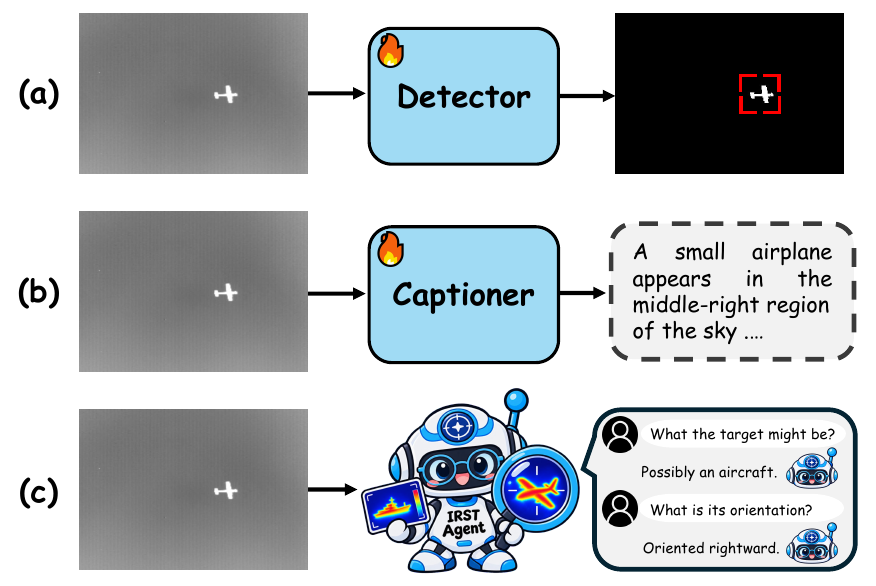}
\caption{Illustration of different task formulations for infrared small targets: (a) obtaining segmentation masks using a detector, (b) generating semantic descriptions using an image captioner, and (c) performing interactive analysis through the proposed agentic framework.}
\label{irstd_comp} 
\end{figure} 

Before the widespread adoption of deep neural networks (DNNs)~\cite{zhao2019object,fu2025reason,li2021survey}, the separation of infrared targets from their surrounding backgrounds was mainly addressed in a model-driven manner, such as filtering background clutter~\cite{Tophat}, exploiting local discrepancies~\cite{MPCM}, and decomposing tensor representations~\cite{MSLSTIPT}.
However, their reliance on specific target-background priors and manually designed features often causes their performance to fall short of the requirements in complex scenarios.
Benefiting from the powerful feature extraction and representation learning capabilities of DNNs, data-driven paradigms have become mainstream in current research, with substantial efforts made in learning strategy development~\cite{ACMNet, L2SKNet} and network architecture design~\cite{DNANet, UIUNet}.
Beyond training from scratch, several recent studies have explored leveraging the generalizable knowledge encoded in pretrained foundation models~\cite{zhang2024irsam,fu2025unified,zhang2025saist} for more accurate perception of infrared small targets.
Despite substantial progress, the objectives of existing IRSTD methods remain largely centered on capturing target locations and morphology through visual outputs, offering limited semantic interpretation of detected targets and their surrounding context.
In contrast, captioning~\cite{wu2020fine,wang2022glcm,zhang2022adaptive} provides an intuitive means to bridge this gap by generating linguistic descriptions of the observed scene from visual inputs.
However, captioning of targets in infrared images has received limited attention, and both dedicated datasets and specialized methods are still lacking.
More importantly, both detection and captioning essentially follow a static output formulation, producing outputs with predetermined form and content once an image is given, but cannot support further analysis in response to varying task requirements.
This falls short of the demands of practical applications, where perception systems are expected to support adaptive analysis and reasoning over detected targets and scene context according to user instructions~\cite{wang2026towards}.
The realization of such interactive cognition for infrared small targets inherently requires the development of an agentic framework~\cite{zhao2024expel,yu2025survey} that establishes a perception–reasoning–action loop.

Currently, intelligent agent systems are typically built upon large language models (LLMs)~\cite{chang2024survey,xi2025rise} and can be functionally organized into three principal components: a perception module, an LLM-based controller, and an action module.
In the context of agentic cognition of infrared small targets, the effectiveness of subsequent reasoning, planning, and action execution largely hinges on accurate upstream perception of the information contained in infrared images.
In contrast, general-purpose LLMs~\cite{brown2020language,ouyang2022training} can readily serve as the cognitive core for instruction-guided reasoning and planning toward further target interpretation and analysis, while many supporting tools in the action module operate deterministically.
Therefore, the key prerequisite for developing an agentic framework for infrared small targets is to ensure the reliability and informativeness of perceptual observations, which typically take the form of visual detection and linguistic descriptions of the input image.
However, beyond the difficulty posed by indistinct appearance to accurate detection, limited semantic cues in infrared images also introduce additional challenges to faithful linguistic descriptions of the observed scene.
Moreover, the joint training of these two heterogeneous perceptual tasks may suffer from mutual interference due to spatial-semantic inconsistency, and how inter-task complementarity can be exploited to facilitate this process remains underexplored.

To tackle the aforementioned problems, we propose IRST-Agent, an agentic framework that advances conventional visual perception of infrared small targets toward interactive cognition.
As illustrated in Fig.~\ref{irstd_comp}, unlike conventional perception paradigms that follow a static output formulation, IRST-Agent adaptively performs further analysis grounded in perceptual observations in response to user instructions.
First, we employ a structured reference generation strategy to enrich existing IRSTD datasets with concise scene descriptions.
Building upon this, a joint perception module consisting of coupled detection and captioning branches is optimized through reciprocal multi-task learning to provide reliable and informative visual-linguistic observations.
Specifically, the configuration of the shared encoder prioritizes the demand for semantic abstraction in captioning, while the resulting contextual cues are in turn leveraged to facilitate target detection, forming task-level reciprocity between the two branches.
Moreover, discriminative visual information embedded in the inputs is adaptively aggregated through a deformable spatio-temporal attention mechanism to further enhance target–background discrimination.
During inference, the LLM-based controller adaptively orchestrates tools in the action module according to user instructions and acquired observations to enable interactive cognition of detected targets.
Extensive experiments on multiple IRSTD datasets demonstrate that IRST-Agent achieves superior performance in both detection and captioning, while enabling interactive target cognition under diverse task requirements.

Our main contributions are summarized as follows:
\begin{enumerate}
\item We propose IRST-Agent, which advances the IRSTD paradigm from visual perception to interactive cognition.
Instead of following a static-output formulation, the proposed agentic framework can perform adaptive target analysis to accommodate diverse task requirements.
\item We develop a reciprocal multi-task learning scheme to coordinate the training of heterogeneous branches within the joint perception module, providing reliable and informative visual-linguistic observations of the targets.
\item We introduce a deformable spatio-temporal attention mechanism, which adaptively aggregates discriminative information embedded in the infrared inputs to enhance target-background discrimination.
\item We design a structured reference generation strategy to augment existing IRSTD datasets with textual descriptions and establish a comprehensive benchmark for visual-linguistic perception, laying a valuable foundation for agentic cognition of infrared small targets.
\end{enumerate}


\section{Related Works}\label{sec2}
\subsection{Infrared Small Target Detection}
Based on the approaches to modeling target–background discrepancies, existing IRSTD methods can be broadly classified into two paradigms: model-driven and data-driven.

Early IRSTD methods predominantly follow the model-driven paradigm, where target–background discrepancies are modeled using handcrafted features and predefined priors.
Representative strategies include filtering-based background estimation~\cite{Tophat, MaxMedian}, low-rank and sparse decomposition~\cite{MSLSTIPT, PSTNN}, and local contrast measurement~\cite{TLLCM, LCM}.
However, the detection performance of these methods in complex scenes often falls short of practical requirements due to their reliance on idealized target patterns and specific background statistics.

Benefiting from the powerful representation learning capabilities of DNNs, the data-driven paradigm has become the prevailing approach in contemporary IRSTD research.
Based on the temporal structure of infrared inputs, data-driven IRSTD methods can be further categorized into single-frame and multi-frame approaches.
In the single-frame setting, Dai et al.~\cite{ACMNet} proposed asymmetric contextual modulation to preserve fine target details during cross-layer feature fusion.
Li et al.~\cite{DNANet} maintained weak target responses across the semantic hierarchy by introducing a dense nested interactive module.
Considering the lack of distinctive textures, Zhang et al.~\cite{ISNet} exploited shape information and introduced edge-aware modules to recover target contours.
Liu et al.~\cite{liu2023infrared} exploited long-range feature correlations to distinguish dim targets from locally similar background structures.
Yuan et al.~\cite{yuan2024sctransnet} inserted spatial-channel cross Transformer blocks into skip connections to model long-range semantic dependencies.
Liu et al.~\cite{liu2024infrared} improved geometric sensitivity to tiny targets by incorporating scale discrepancy and center displacement into the IoU loss.
Leveraging the foundation models, Fu et al.~\cite{fu2025unified} generated self-prompts from shallow-layer features to compensate for fine-grained target details lost in deep encoding.
Xu et al.~\cite{xu2025hdnet} complemented spatial features with frequency-domain representations to suppress background interference.
Observing the indiscriminate amplification of high-frequency noise, Yuan et al.~\cite{yuan2026seeing} purified the fused features under low-frequency guidance to reduce false alarms.
Li et al.~\cite{li2026dynamic} further generated dynamic high-frequency filters to distinguish targets from target-like high-frequency clutter such as bright corners and broken clouds.
Wu et al.~\cite{wu2026rpcanet} integrated low-rank priors into deep unfolding, leveraging cross-stage memory to disentangle sparse targets from complex backgrounds.

In contrast, multi-frame approaches exploit additional temporal cues to better discriminate small targets from background clutter.
Yan et al.\cite{yan2023stdmanet} utilized inter-frame differences at multiple temporal scales to capture the motion dynamics of dim targets.
Li et al.~\cite{li2023dtum} introduced a direction-coded convolution block to encode motion directions into feature representations for enhanced target perception.
In addition to spatiotemporal features, Duan et al.~\cite{duan2024triple} incorporated Fourier-based frequency representations to enhance the characterization of moving infrared targets.
Huang et al.~\cite{huang2024lmaformer} integrated local motion-aware attention into a multi-scale fusion Transformer to enhance target–background discrimination in dynamic scenes.
Zhang et al.~\cite{zhang2025mocid} modeled frame-to-frame displacement with a Mamba-based module, explicitly distinguishing the motion of targets from that of background noise.
To exploit long-term temporal dependency, Ying et al.~\cite{ying2025RFR} proposed a recurrent feature refinement framework, enabling existing single-frame networks to benefit from temporal context.
Shen et al.~\cite{shen2025lvnet} designed a hybrid architecture that couples a multi-scale CNN frontend with a U-shaped video Transformer, preserving the local features while modeling spatio-temporal dependencies.
He et al.~\cite{he2025demnet} developed a motion encoding module to capture target locations and temporal variations to compensate for weak spatial cues in individual frames.
Zhang et al.~\cite{zhang2026adsunet} incorporated a complementary attention mechanism into a Siamese U-Net to adaptively fuse accumulated saliency and inter-frame differences.
Considering large target displacements, Deng et al.~\cite{deng2026aligner} introduced a dynamic query aligner with pyramid deformable convolutions, enabling robust feature matching of fast-moving targets across frames.
Fang et al.~\cite{fang2026spatio} fused temporal difference into 3D convolution to capture multi-scale motion context, effectively suppressing pseudo-motion clutter.
More recently, Li et al.~\cite{li2026probing} reformulated detection as one-dimensional anomaly detection along the temporal profile, achieving robust detection of targets in the time dimension.

\subsection{Large Language Model Agent}
Unlike conventional models that primarily perform isolated input–output inference, intelligent agents pursue task objectives through iterative cycles of environmental perception, autonomous decision-making, and action execution~\cite{yehudai2025survey}.
Early agentic frameworks are primarily built upon predefined decision policies, which often constrain their adaptive interaction capabilities in complex environments~\cite{sapkota2025ai}.
Currently, LLMs are increasingly adopted as the cognitive core of agentic frameworks due to their strong reasoning and instruction comprehension capabilities~\cite{xi2025rise}, working in conjunction with perception and action modules.

The perception module serves as the interface between the environment and the reasoning controller, providing task-relevant representations for subsequent cognition.
Anderson et al.~\cite{anderson2018bottom} combined region features from an object detector with top-down attention to focus on salient objects.
Cornia et al.~\cite{cornia2020meshed} exploited multi-level visual relationships through a meshed-memory Transformer.
Benefiting from large-scale pretraining, Li et al.~\cite{li2022blip} bootstrapped noisy web captions to unify vision-language understanding and generation.
To handle high-resolution inputs efficiently, Vasu et al.~\cite{vasu2025fastvlm} designed a hybrid vision encoder that reduces visual tokens for multimodal LLMs.
Moving beyond image-only perception, Xiao et al.~\cite{xiao2024florence} unified captioning, detection, and segmentation into a prompt-based sequence-to-sequence framework.
Yuan et al.~\cite{yuan2026sa2va} further integrated SAM 2 with a multimodal LLM to jointly segment and describe targets in images and videos.
Complementing perceptual grounding and LLM-based reasoning, advances have also been made in the action module to improve the ability of agents to translate plans into concrete operations.
Schick et al.~\cite{schick2023toolformer} leveraged self-supervised learning for external API invocation, extending LLM capabilities through computational tools and external knowledge.
To handle complex multi-tool instructions, Qin et al.~\cite{qin2024toolllm} introduced a depth-first search-based decision tree that explores alternative sequences of API calls.
Qian et al.~\cite{qian2026toolrl} designed fine-grained rewards for tool selection and argument prediction within reinforcement learning, improving generalization to unfamiliar tool-use scenarios.

Beyond commonly explored application scenarios, various LLM-based agentic frameworks have also been developed for remote sensing tasks~\cite{talemi2026agentic}.
Guo et al.~\cite{guo2024remote} connected ChatGPT with various remote sensing models and injected visual cues to compensate for the inability of LLMs to perceive images directly.
To provide reliable visual perception, Liu et al.~\cite{liu2024change} trained a dedicated change interpretation model as the eyes of an LLM-driven agent, jointly performing change detection and change captioning.
Liu et al.~\cite{liu2025rescueadi} extended LLM-driven agents to disaster scenes, where multiple sequentially correlated interpretation tasks are planned and executed for comprehensive damage analysis.
For urban change analysis, Xiao et al.~\cite{xiao2025llm} orchestrated interchangeable vision foundation models through an LLM-based planner, answering quantitative, comparative, and localized queries without retraining.
Hu et al.~\cite{hu2026ringmo} further unified perception and reasoning over optical, SAR, and infrared imagery from satellite and UAV platforms, using separate embedding layers to reduce cross-modal interference.
However, how to design an agent for interactive cognition of infrared small targets remains largely unexplored, particularly in overcoming perceptual challenges arising from indistinct target appearances and limited semantic cues.

\begin{figure*}[]
\centering 
\includegraphics[width=\textwidth]{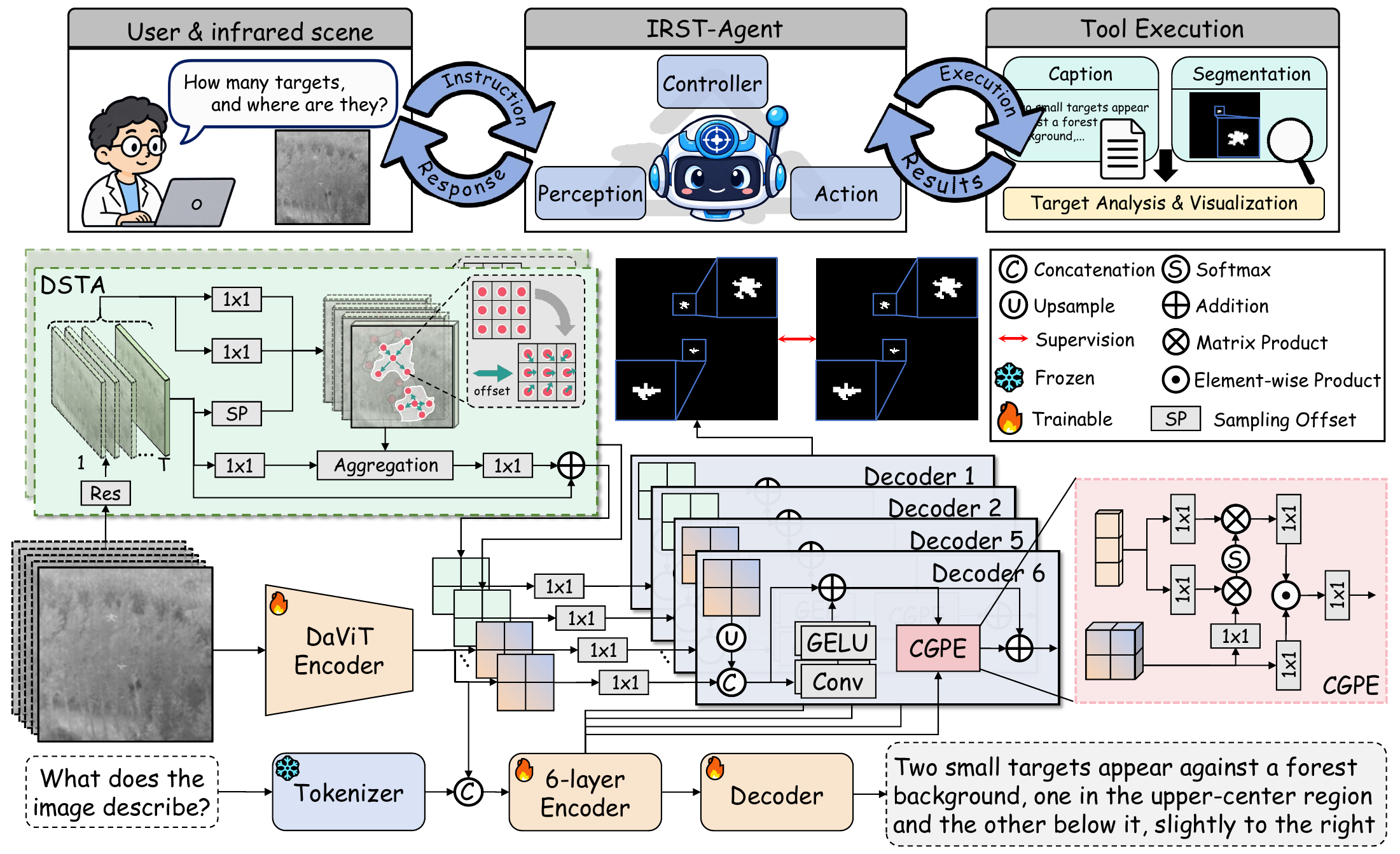}
\caption{Architectural overview of the proposed IRST-Agent for interactive cognition of infrared small targets in response to user instructions, grounded in reliable and informative visual-linguistic observations from the joint perception module.}
\label{joint_per} 
\end{figure*} 

\section{Methodology}\label{sec3}
Fig.~\ref{joint_per} illustrates the overall architecture of IRST-Agent for interactive cognition of infrared small targets, which comprises a joint perception module, an LLM-based controller, and an action module.
The input infrared image or sequence is first fed into the shared encoder of the joint perception module, where the extracted features are subsequently fed into the coupled detection and captioning branches, respectively.
Under the reciprocal multi-task learning scheme, a deformable spatio-temporal attention mechanism is introduced to enrich the detection branch with adaptively aggregated spatial details.
Meanwhile, holistic semantic understanding acquired by the captioning branch is leveraged to further facilitate target–background discrimination via a context-guided perceptual enhancement module.
Grounded in the acquired visual-linguistic observations, the LLM-based controller autonomously orchestrates tools in the action module according to user instructions to perform interactive target analysis during inference.


\subsection{Problem Formulation}
Given an infrared sequence $\mathcal{I}=\{I_t\}_{t=1}^{T}$ of length $T$, where $I_t\in\mathbb{R}^{H\times W}$ denotes the $t$-th infrared frame, the joint perception module provides visual-linguistic observations through detection and captioning to ground subsequent reasoning and action execution.
Specifically, for the joint visual-linguistic perception task, we consider a training dataset $\mathcal{D}=\{(\mathcal{I}_i,m_i,c_i)\}_{i=1}^{N}$, where each input sequence $\mathcal{I}_i$ is paired with a ground-truth target mask $m_i\in{0,1}^{H\times W}$ and a reference caption $c_i$. For multi-frame inputs, the target mask corresponds to the last frame of the sequence.
Accordingly, the learning objective of the joint perception module $\mathcal{F}_{\theta}(\cdot)$ can be formulated as minimizing the discrepancies between the output visual-linguistic predictions and their corresponding ground truths:
\begin{equation}
\min_{\theta}\frac{1}{N}\sum_{i=1}^{N}
\mathcal{L}\!\left(\mathcal{F}_{\theta}(\mathcal{I}_i),(m_i,c_i)\right),
\label{eq:joint_learning_objective}
\end{equation} 
where $\mathcal{L}(\cdot,\cdot)$ denotes the joint supervision loss for detection and captioning.
Based on the perceptual information provided by the joint perception module, IRST-Agent performs task-adaptive analysis and interpretation of infrared small targets according to a user instruction $\tau$, producing a textual response $A$, a visual output $V$, or both, depending on the specific task requirements:
\begin{equation}
\mathcal{R}=\mathcal{G}\left(\tau, \mathcal{F}_\theta(\mathcal{I})\right), \quad \mathcal{R} \in\{A, V,(A, V)\},
\end{equation}
where $\mathcal{G}(\cdot)$ denotes the agentic process involving LLM-based reasoning and tool execution, and $\mathcal{R}$ represents the outcome of interactive target cognition.

\subsection{Reciprocal Multi-task Learning}
Reliable visual-linguistic perceptual observations constitute a key prerequisite for developing an agentic framework for infrared small targets. 
For visual detection, distinguishing small targets with indistinct appearances from complex backgrounds requires the capture of fine-grained spatial details. In contrast, generating faithful linguistic descriptions of semantically ambiguous infrared imagery relies on higher-level semantic abstraction.
Under these circumstances, the joint learning of detection and captioning may suffer from mutual interference arising from spatial–semantic inconsistency.

To overcome this limitation, we develop a reciprocal multi-task learning scheme to reconcile the distinct demands of detection and captioning within the joint perception module.
Given the limited semantic cues in infrared imagery and the substantial supervision required to train image captioning models from scratch, we adopt the DaViT visual encoder pretrained in Florence-2~\cite{xiao2024florence} as the shared backbone to prioritize the semantic abstraction needs of captioning.
Specifically, given the reference frame $I_T\in\mathbb{R}^{H\times W}$ of the input sequence $\mathcal{I}$, the hierarchical visual features extracted from the shared DaViT encoder $\mathcal{E}(\cdot)$ can be denoted as:
\begin{equation}
\{\mathbf{F}_l\}_{l=1}^{4} = \mathcal{E}(I_T),
\label{first}
\end{equation}
where $\mathbf{F}_l \in \mathbb{R}^{\frac{H}{2^{l+1}}\times\frac{W}{2^{l+1}}\times 2^l C}$ denotes the feature map at the $l$-th stage, with $C=64$.
The resulting visual features are then forwarded to the coupled detection and captioning branches for joint visual-linguistic perception.
Within the captioning branch, the final-stage visual features are concatenated with the token embeddings of the textual prompt $P$ and subsequently fed into the six-layer multimodal encoder $\mathcal{T}_{\mathrm{enc}}(\cdot)$ of Florence-2 to obtain contextualized representations:
\begin{equation}
\{\mathbf{H}_j\}_{j=1}^{6}
= \mathcal{T}_{\mathrm{enc}}\!\left(
[\mathbf{F}_4;\,\psi(P)]
\right),
\end{equation}
where $\psi(\cdot)$ denotes the text tokenization and embedding process, and $P$ is set to ``What does the image describe?'' following the default configuration of Florence-2.
Based on the final contextualized representations, the predicted scene description $\hat{c}$ is generated by the captioning decoder $\mathcal{T}_{\mathrm{dec}}(\cdot)$, which is trained using a token-level cross-entropy loss:
\begin{equation}
\mathcal{L}_{\mathrm{caption}}
= -\frac{1}{K}\sum_{k=1}^{K}
\log \hat{p}_k(c_{k}),
\end{equation}
where $K$ denotes the number of tokens in the reference caption $c$, $c_{k}$ represents its $k$-th token 
and $\hat{p}_k(\cdot)$ denotes the predicted token probability distribution at position $k$.
Meanwhile, within the detection branch, a high-resolution feature pathway is introduced in addition to the visual features extracted by the shared encoder to compensate for the attenuation of fine-grained spatial details:
\begin{equation}
\mathbf{S}_i=\mathcal{R}_i(I_T),\quad i=1,2,
\end{equation}
where $\mathcal{R}_i(\cdot)$ is implemented through a residual convolutional block, yielding $\mathbf{S}_i\in\mathbb{R}^{\frac{H}{2^{i-1}}\times\frac{W}{2^{i-1}}\times 8\cdot2^{i}}$.
Accordingly, the encoded representations employed in the detection branch are augmented to form $\{\hat{\mathbf{F}}_l\}_{l=1}^{6}$:
\begin{equation}
\hat{\mathbf{F}}_l =
\begin{cases}
\mathbf{S}_l, & l\leq 2,\\
\operatorname{Conv}_{1\times1}(\mathbf{F}_{l-2}), & l>2.
\end{cases} \label{detect_feature}
\end{equation}
where each $1\times1$ convolutional layer produces $8\cdot2^l$ output channels.
Thereafter, spatial resolution is progressively recovered within the detection decoder in a coarse-to-fine manner:
\begin{equation}
\mathbf{Z}_l =
\begin{cases}
\mathcal{B}_l\left([\operatorname{Up}(\hat{\mathbf{F}}_6);\hat{\mathbf{F}}_l]\right), & l=5,\\
\mathcal{B}_l\left([\operatorname{Up}(\mathbf{U}_{l+1});\hat{\mathbf{F}}_l]\right), & l<5,
\end{cases}
\label{eq:decoder_fusion}
\end{equation}
where $\mathbf{U}_{l+1}$ denotes the output of the preceding decoder stage, $\operatorname{Up}(\cdot)$ denotes the upsampling operation, and the cross-scale feature fusion block $\mathcal{B}_l(\cdot)$ is implemented by a $1\times1$ convolution and a GELU activation function.
Rather than directly adopting $\mathbf{Z}_l$ as the output of each decoding stage, we introduce a context-guided perceptual enhancement module to refine the fused representations for more effective target–background discrimination:
\begin{equation}
\mathbf{U}_l = \mathbf{Z}_l + \operatorname{Conv}_{1\times1}\left(\mathbf{C}_l\right),
\end{equation}
where the contextual cues $\mathbf{C}_l$ are obtained as:
\begin{equation}
\mathbf{C}_l = 
\operatorname{Conv}_{1\times1}(\mathbf{Z}_l)
\odot
\operatorname{Conv}_{1\times1}\left(
\operatorname{Softmax}(\mathbf{Q}_l\mathbf{K}_l^\top)
\mathbf{V}_l \right),
\label{eq:cgpe}
\end{equation}
where $\mathbf{Q}_l$ is projected from $\mathbf{Z}_l$, while $\mathbf{K}_l$ and $\mathbf{V}_l$ are projected from $\mathbf{H}_l$, with $\odot$ denoting element-wise multiplication.
Upon completion of the decoding process, the final-stage outputs $\mathbf{U}_1$ are forwarded to the detection head $\Phi_{\mathrm{det}}(\cdot)$ to produce the prediction map $\hat{m}$ under the joint supervision of binary cross-entropy and soft Dice losses:
\begin{equation}
\mathcal{L}_{\mathrm{detect}}
= -\frac{1}{HW}\sum_{i=1}^{HW}\log P(m_i\mid\hat{m}_i) +1-\frac{2\sum_i m_i\hat{m}_i+\epsilon}
{\sum_i m_i+\sum_i\hat{m}_i+\epsilon},
\label{eq:detection_loss}
\end{equation}
where $P(m_i\mid\hat{m}_i)$ denotes the predicted probability assigned to the ground truth at pixel position $i$, and $\epsilon$ is a smoothing constant.
With task-level reciprocity established between the two branches, the overall optimization objective of the joint perception module is formulated as:
\begin{equation}
\mathcal{L}_{\mathrm{joint}}
=\mathcal{L}_{\mathrm{caption}}+\mathcal{L}_{\mathrm{detect}}.
\end{equation}

\subsection{Deformable Spatio-Temporal Attention}
To enrich target representations, existing IRSTD methods commonly employ attention mechanisms during feature encoding to aggregate spatial context across neighboring regions and adjacent frames.
However, existing attention mechanisms often rely on fixed receptive fields for contextual aggregation, which cannot adequately accommodate the irregular spatial patterns of infrared small targets arising from variations in scale and appearance.
This limitation is further exacerbated in multi-frame settings, where irregular target motion makes reliable cross-frame feature correspondences difficult to establish with fixed sampling grids.
In contrast, adaptively deforming the local sampling geometry according to the input representations enables more effective aggregation of target-discriminative information.

\begin{figure*}[t]
\centering
\includegraphics[width=\textwidth]{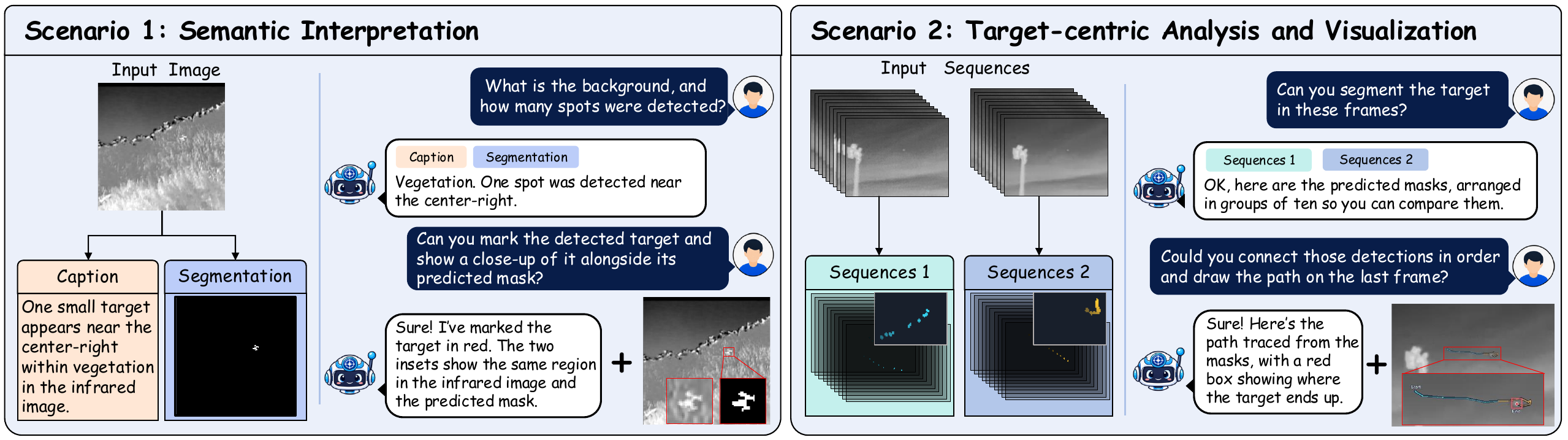}
\caption{Illustration of two representative scenarios of observation-grounded interactive cognition with IRST-Agent: scene interpretation, target localization, and visual inspection in the single-frame setting (left), and motion trajectory visualization in the multi-frame setting (right).}
\label{User_scenario}
\end{figure*}

Motivated by this insight, we introduce a deformable spatio-temporal attention mechanism into the detection branch to further enhance target–background discrimination.
For each feature map $\mathbf{S}_i$ ($i=1,2$) extracted along the high-resolution pathway, a regular sampling neighborhood is initially defined around each query location $\mathbf{x}\in\Omega_i$ with reference displacements $\{\mathbf{r}_k\}_{k=1}^{9}$, where $\Omega_i$ denotes the spatial domain of $\mathbf{S}_i$.
To overcome the constraints of fixed sampling grids, we adaptively predict the sampling offsets associated with each query location according to the visual content encoded in the reference frame:
\begin{equation}
\Delta\mathbf{X}_i=\rho\,\tanh\!\left(\Phi_{i}(\mathbf{S}_i)\right) \in\mathbb{R}^{\frac{H}{2^{i-1}}\times\frac{W}{2^{i-1}}\times 9 \times 2},
\label{eq:dsna_offset}
\end{equation}
where $\Phi_i(\cdot)$ is implemented by a convolutional layer, and $\rho$ is used to control the magnitude of the sampling offsets.
Accordingly, the deformed sampling neighborhood for each query location $\mathbf{x}$ is given by:
\begin{equation}
\mathcal{N}_i(\mathbf{x}) =
\left\{
\mathbf{x}+\mathbf{r}_k+
\Delta\mathbf{X}_i(\mathbf{x},k)
\right\}_{k=1}^{9}.
\label{eq:dsta_neighborhood}
\end{equation}
Based on the resulting deformed sampling neighborhoods, target-discriminative information is aggregated across spatial and temporal dimensions by querying the representations of individual frames with those of the reference frame:
\begin{equation}
(\mathbf{Q}_i,\mathbf{K}_{i,t},\mathbf{V}_{i,t})
=\bigl(\phi_q(\mathbf{S}_i),
\phi_k(\mathcal{R}_i(I_t)),
\phi_v(\mathcal{R}_i(I_t))\bigr),
\label{eq:dsna_qkv}
\end{equation}
where $t\in\{1,\ldots,T\}$, and the projection functions $\phi_q$, $\phi_k$, and $\phi_v$ are implemented by $1\times1$ convolutions with $d$ output channels.
For each query location $\mathbf{x}$, target-discriminative cues within the corresponding deformed sampling neighborhood of each frame are selectively aggregated via
\begin{equation}
\mathbf{u}_{i,t}(\mathbf{x}) =
\mathcal{J}(\mathbf{V}_{i,t}\mid\mathcal{N}_i(\mathbf{x}))^{\top}
\sigma\!\left(
\frac{\mathcal{J}(\mathbf{K}_{i,t}\mid\mathcal{N}_i(\mathbf{x}))
\mathbf{Q}_i(\mathbf{x})}{\sqrt{d}}
\right),
\label{eq:dsna_spatial}
\end{equation}
where $\mathcal{J}(\cdot\mid\mathcal{N}_i(\mathbf{x}))$ and $\sigma(\cdot)$ denote bilinear sampling and softmax normalization over each sampling neighborhood, respectively.
The spatially aggregated representations are then integrated along the temporal dimension to consolidate target-discriminative information across the entire input infrared sequence:
\begin{equation}
\tilde{\mathbf{u}}_i(\mathbf{x}) =
\sum_{t=1}^{T}
\frac{\exp(a_{i,t}(\mathbf{x}))}
{\sum_{t'=1}^{T}\exp(a_{i,t'}(\mathbf{x}))}
\mathbf{u}_{i,t}(\mathbf{x}),
\label{eq:dsna_temporal}
\end{equation}
where the temporal weight $a_t(\mathbf{x})$ for each frame is computed as
\begin{equation}
a_{i,t}(\mathbf{x}) =
\log\sum_{k=1}^{9}\exp\!\left(
\left[
\frac{\mathcal{J}(\mathbf{K}_{i,t}\mid\mathcal{N}_i(\mathbf{x}))
\mathbf{Q}_i(\mathbf{x})}{\sqrt{d}}
\right]_k
\right),
\end{equation}
with $[\cdot]_k$ denoting the $k$-th element of a vector.
Finally, $\tilde{\mathbf{u}}_i(\mathbf{x})$ is assembled over the spatial domain $\Omega_i$ to form $\tilde{\mathbf{U}}_i$, which is incorporated into the corresponding high-resolution features to further enhance target-background discrimination:
\begin{equation}
\hat{\mathbf{S}_i}=\mathbf{S}_i+\operatorname{Conv}_{1\times1}(\tilde{\mathbf{U}}_i),
\label{eq:dsna_output}
\end{equation}
where the $1\times1$ convolution is employed for channel alignment. The enriched representations $\hat{\mathbf{S}}_i$ are used in place of $\mathbf{S}_i$ in Eq.~\eqref{detect_feature} in the detection branch.

\subsection{Observation-Grounded Interactive Cognition}
\label{sec:interaction}
Once reliable and informative visual-linguistic observations have been acquired, the key to realizing adaptive analysis of infrared small targets within the agentic framework lies in how to effectively harness the acquired perceptual information to facilitate subsequent reasoning and task-specific action execution.

To this end, we realize interactive cognition within IRST-Agent in an observation-grounded manner.
As illustrated in Fig.~\ref{User_scenario}, the proposed IRST-Agent leverages the acquired perceptual information to generate task-adaptive responses in accordance with diverse user instructions.
Specifically, the agentic process $\mathcal{G}(\cdot)$ takes the predicted mask $\hat{m}$ and scene caption $\hat{c}$ as complementary sources of perceptual evidence to support 
instruction-driven interpretation and analysis.
Given the relatively well-characterized task structure and analytical operations underlying infrared small target cognition, we decouple the agentic process into LLM-based planning and deterministic tool execution to enable flexible instruction understanding without incurring additional post-training costs.
Based on the user instruction $\tau$, the LLM-based controller
translates the underlying user intent into a structured
tool call $\pi$, which is subsequently executed by the
tool executor using the acquired perceptual outputs and
input infrared sequence:
\begin{equation}
\pi = \operatorname{Plan}(\tau), \qquad
e = \operatorname{Exec}(\pi;\, \hat{m},\, \hat{c},\, \mathcal{I}),
\label{eq:agent_exec}
\end{equation}
where $e$ denotes the outcome of tool execution.
Subsequently, the final response $\mathcal{R}$ is returned to the user in the form of an LLM-generated textual response $A$, a tool-rendered visual output $V$, or both, depending on the specific task requirements.
Moreover, the acquired perceptual observations are retained throughout multi-turn interactions, allowing successive user instructions concerning the same infrared scene to be addressed without redundant perceptual inference.
Within the action module, task-specific operations are performed on different forms of perceptual evidence according to the user instruction. While semantic interpretation primarily draws upon the contextual information conveyed by $\hat{c}$, target-centric analysis and visualization are performed through deterministic operations on $\hat{m}$ and $\mathcal{I}$.
To better support target-centric analysis, connected-component analysis is performed on $\hat{m}$ to extract structured instance-level target information, including the target count and instance-level geometric attributes (i.e., centroids and bounding boxes).
Based on the extracted geometric attributes, bounding boxes can be rendered to explicitly indicate target locations, while the corresponding image patches can be magnified to facilitate close examination of targets with extremely limited spatial extent.
For temporal analysis of the input infrared sequence, frame-wise perceptual observations can be acquired through the joint perception module.
The temporal evolution of the acquired perceptual cues can be further analyzed to visualize motion trajectories and characterize target dynamics.

\begin{table*}[t]
\footnotesize
\renewcommand\arraystretch{1.1}
\setlength{\tabcolsep}{6pt}
\centering
\caption{Comparison of IRSTD performance on the NUAA-SIRST, IRSTD-1K, and NUDT-SIRST datasets under the single-frame setting in terms of IoU~(\%), \(F_1\) (\%), \(P_d\) (\%), and \(F_a\) (\(10^{-6}\)). Best results are highlighted in bold.}
\label{tab:segmentation_sources}
\begin{tabular}{l|c|rrrr|rrrr|rrrr}
\toprule
\multirow{2}{*}{Method} & \multirow{2}{*}{Venue} &
\multicolumn{4}{c|}{NUAA-SIRST} &
\multicolumn{4}{c|}{IRSTD-1K} &
\multicolumn{4}{c}{NUDT-SIRST} \\
\cline{3-14}
& & IoU $\uparrow$ & $F_1$ $\uparrow$ & $P_d$ $\uparrow$ & $F_a\downarrow$
& IoU $\uparrow$ & $F_1$ $\uparrow$ & $P_d$ $\uparrow$ & $F_a\downarrow$
& IoU $\uparrow$ & $F_1$ $\uparrow$ & $P_d$ $\uparrow$ & $F_a\downarrow$ \\
\midrule
Top-Hat~\cite{Tophat} & $\text{OE}_{96}$
& 13.29 & 23.47 & 85.93 & 1172.43
& 5.66 & 10.72 & 72.11 & 733.33
& 22.24 & 36.39 & 91.64 & 820.09 \\
Max-Median~\cite{MaxMedian} & $\text{SPIE}_{99}$
&5.71  &10.80  &73.76   &196.80 
&2.51  &4.90  &41.16   & 115.31
&5.38  &10.22  &67.51   &211.92 \\
MPCM~\cite{MPCM} & $\text{PR}_{16}$
& 21.49 & 35.37 & 84.79 & 27.17
& 10.51 & 19.02 & 63.61 & 35.98
& 9.07 & 16.62 & 66.24 & 207.90 \\
PSTNN~\cite{PSTNN} & $\text{RS}_{19}$
& 27.19 & 42.76 & 91.25 & 93.26
& 9.47 & 17.30 & 67.69 & 83.66
& 23.81 & 38.47 & 85.29 & 119.63 \\
\midrule
ACMNet~\cite{ACMNet} & $\text{WACV}_{21}$
& 56.29 & 72.03 & 83.27 & 23.03
& 39.08 & 56.20 & 87.07 & 170.05
& 55.40 & 71.30 & 90.58 & 56.23 \\
DNANet~\cite{DNANet} & $\text{TIP}_{22}$
& 71.70 & 83.52 & 94.68 & 10.20
& 62.18 & 76.68 & 86.73 & 11.84
& 78.58 & 88.00 & 96.83 & 19.26 \\
UIUNet~\cite{UIUNet} & $\text{TIP}_{23}$
& 72.78 & 84.24 & 95.82 & 18.25
& 63.77 & 77.88 & 89.80 & 18.22
& 69.09 & 81.72 & 97.57 & 78.20 \\
SCTransNet~\cite{yuan2024sctransnet} & $\text{TGRS}_{24}$
& 72.57 & 84.11 & 95.82 & 10.70
& 67.42 & 80.54 & 90.48 & 11.08
& 78.94 & 88.23 & 95.98 & 17.92 \\
MSHNet~\cite{liu2024infrared} & $\text{CVPR}_{24}$
& 71.10 & 83.11 & 95.44 & 11.48
& 66.42 & 79.82 & 90.82 & 12.37
& 79.03 & 88.29 & 96.40 & 20.87 \\
L2SKNet~\cite{L2SKNet} & $\text{TGRS}_{25}$
& 70.91 & 82.98 & 93.92 & 15.40
& 62.42 & 76.86 & 87.76 & 18.52
& 77.23 & 87.15 & 95.98 & 29.30 \\
HDNet~\cite{xu2025hdnet} & $\text{TGRS}_{25}$
& 72.43 & 84.01 & 97.34 & 13.69
& 65.10 & 78.86 & 90.48 & 11.24
& 78.17 & 87.75 & 96.61 & 19.05 \\
FGARNet~\cite{peng2026infrared} & $\text{TGRS}_{26}$
& 72.14 & 83.81 & 96.58 & 21.96
& 63.63 & 77.77 & 87.07 & 13.51
& 73.40 & 84.66 & 95.77 & 41.07 \\
DHiF~\cite{li2026dynamic} & $\text{TCSVT}_{26}$
& 69.88 & 82.27 & 93.92 & 13.83
& 66.18 & 79.65 & 89.12 & 14.20
& 78.04 & 87.66 & 96.72 & 19.26 \\
NS-FPN~\cite{yuan2026seeing} & $\text{CVPR}_{26}$
& 71.18 & 83.16 & 96.96 & 21.18
& 62.25 & 76.73 & 90.82 & 18.37
& 70.14 & 82.45 & 91.53 & 21.79 \\
RPCANet++~\cite{wu2026rpcanet} & $\text{TPAMI}_{26}$
& 65.13 & 78.88 & 93.54 & 28.95
& 61.56 & 76.21 & 86.73 & 34.69
& 89.17 & 94.28 & 95.87 & 15.76 \\
\midrule
\rowcolor{blue!8}
IRST-Agent & Ours
& \textbf{72.82} & \textbf{84.27} & \textbf{98.48} & \textbf{8.49}
& \textbf{72.04} & \textbf{83.75} & \textbf{91.16} & \textbf{5.31}
& \textbf{89.23} & \textbf{94.31} & \textbf{99.05} & \textbf{9.26} \\
\bottomrule
\end{tabular}
\end{table*}

\section{Experiments}\label{sec4}
\subsection{Experimental Setup}
\subsubsection{Dataset}
To evaluate the effectiveness of the proposed method in joint visual-linguistic perception of infrared small targets, we employ five publicly available IRSTD datasets, including NUAA-SIRST~\cite{ACMNet}, IRSTD-1K~\cite{ISNet}, and NUDT-SIRST~\cite{DNANet} for the single-frame setting, as well as MIRSDT~\cite{li2023dtum} and a subset of IRDST~\cite{sun2023receptive} for the multi-frame setting. All images are resized to $256\times256$.

\subsubsection{Evaluation Metrics}
To comprehensively assess the perception performance of IRST-Agent, we adopt various evaluation metrics used in infrared small target detection and image captioning. 
For the detection task, we employ four evaluation metrics (IoU, $F_1$, $P_d$ and $F_a$) to assess performance at both pixel and target levels. For the captioning task, seven metrics (BLEU-1 to BLEU-4, METEOR, ROUGE-L, and CIDEr-D) are adopted to assess the semantic agreement between generated and reference captions.

Details on dataset preparation, evaluation metrics, and implementation are given in the supplementary material.

\subsection{Experimental Results}
\subsubsection{Comparison Methods}
To comprehensively evaluate the effectiveness of the proposed agentic framework in joint visual-linguistic perception of infrared small targets, we compare IRST-Agent with a broad range of state-of-the-art methods for both detection and captioning.
For the detection task, the baselines comprise 15 IRSTD detectors under the single-frame setting (Top-Hat~\cite{Tophat}, Max-Median~\cite{MaxMedian}, MPCM~\cite{MPCM},
PSTNN~\cite{PSTNN}, ACMNet~\cite{ACMNet}, DNANet~\cite{DNANet},
UIUNet~\cite{UIUNet}, SCTransNet~\cite{yuan2024sctransnet},
MSHNet~\cite{liu2024infrared}, L2SKNet~\cite{L2SKNet},
HDNet~\cite{xu2025hdnet}, FGARNet~\cite{peng2026infrared},
DHiF~\cite{li2026dynamic}, NS-FPN~\cite{yuan2026seeing},
and RPCANet++~\cite{wu2026rpcanet}) and 3 IRSTD detectors under the multi-frame setting (DTUM~\cite{li2023dtum}, DEMNet~\cite{he2025demnet},
and ADSUNet~\cite{zhang2026adsunet}). For the captioning task, the baselines include 12 image captioners (Up-Down~\cite{anderson2018bottom}, AoANet~\cite{huang2019attention},
M$^2$~\cite{cornia2020meshed}, GIT-Base~\cite{wang2022git},
BLIP-Base~\cite{li2022blip}, GRIT~\cite{nguyen2022grit},
ExpansionNet v2~\cite{hu2023exploiting},
Florence-2-base~\cite{xiao2024florence},
SmolVLM~\cite{marafioti2025smolvlm}, Qwen3-VL-2B~\cite{bai2025qwenvl},
FastVLM~\cite{vasu2025fastvlm}, and Sa2VA~\cite{yuan2026sa2va}).

\begin{figure*}[]
\centering  
\subfloat[NUAA-SIRST]{\includegraphics[width=0.33\textwidth]{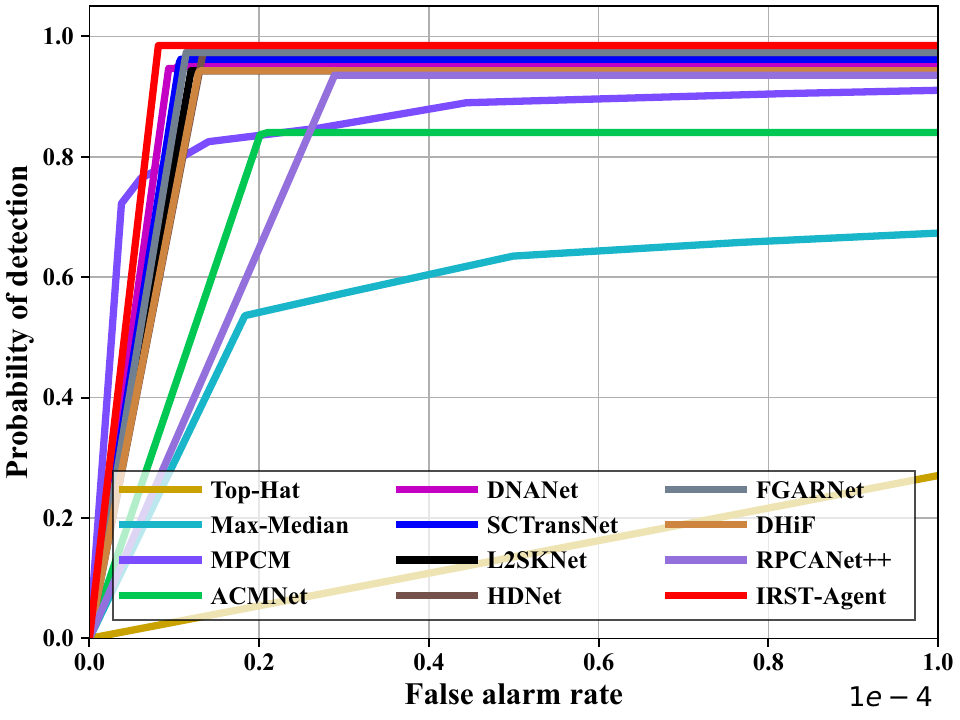}}
\subfloat[NUDT-SIRST]{\includegraphics[width=0.33\textwidth]{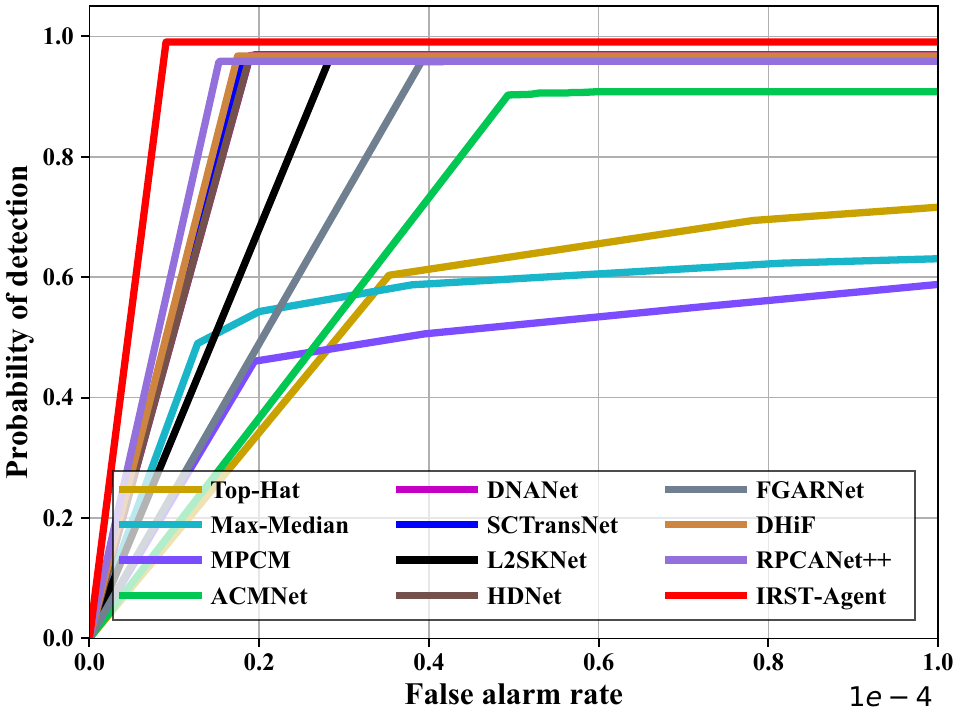}} 
\subfloat[IRSTD-1K]{\includegraphics[width=0.33\textwidth]{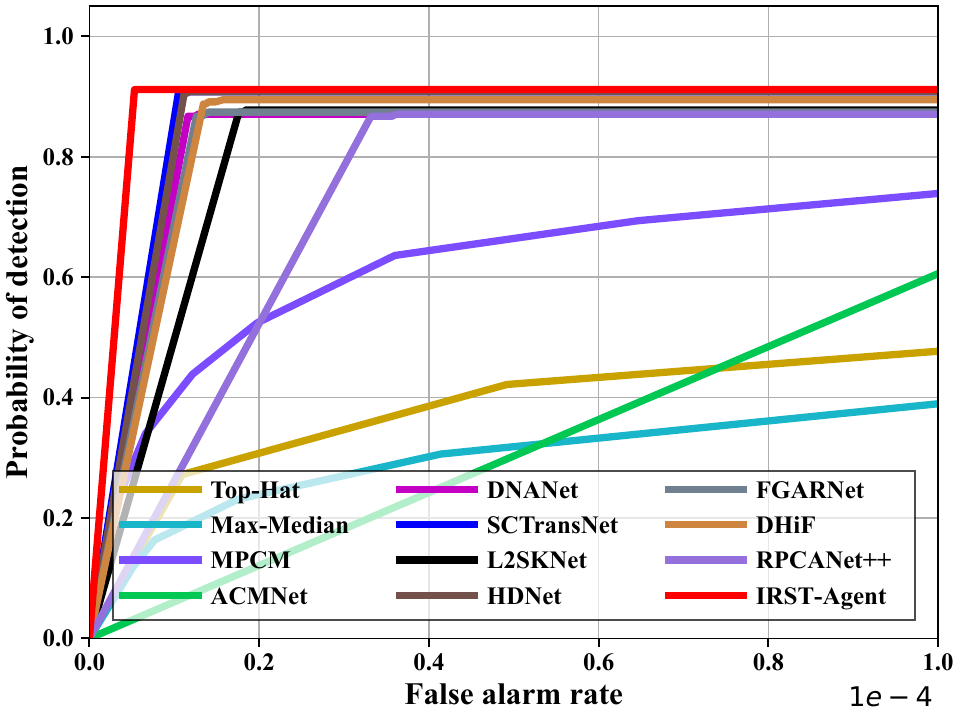}}
\caption{ROC curves of different methods on NUAA-SIRST, NUDT-SIRST, and IRSTD-1K datasets.}
\label{istd_roc}
\end{figure*}

\begin{table}[]
\footnotesize
\renewcommand\arraystretch{1.1}
\setlength{\tabcolsep}{6.5pt}
\centering
\caption{Comparison of overall IRSTD performance across the three single-frame datasets in terms of IoU~(\%), \(F_1\) (\%), \(P_d\) (\%), and \(F_a\)~(\(10^{-6}\)). Best results are highlighted in bold.}
\label{tab:segmentation_all}
\begin{tabular}{l|c|rrrr}
\toprule
Method & Venue & IoU $\uparrow$ & $F_1$ $\uparrow$ & $P_d$ $\uparrow$ & $F_a\downarrow$ \\
\midrule
Top-Hat~\cite{Tophat} & $\text{OE}_{96}$
& 17.88 & 30.34 & 86.82 & 873.81 \\
Max-Median~\cite{MaxMedian} & $\text{SPIE}_{99}$
&5.17  & 9.84  & 63.45   & 190.93  \\
MPCM~\cite{MPCM} & $\text{PR}_{16}$
& 11.34 & 20.38 & 68.97 & 140.03 \\
PSTNN~\cite{PSTNN} & $\text{RS}_{19}$
& 23.02 & 37.42 & 82.89 & 107.70 \\
\midrule
ACMNet~\cite{ACMNet} & $\text{WACV}_{21}$
& 53.42 & 69.64 & 88.62 & 70.85 \\
DNANet~\cite{DNANet} & $\text{TIP}_{22}$
& 75.64 & 86.13 & 94.47 & 16.08 \\
UIUNet~\cite{UIUNet} & $\text{TIP}_{23}$
& 69.30 & 81.87 & 95.74 & 55.14 \\
SCTransNet~\cite{yuan2024sctransnet} & $\text{TGRS}_{24}$
& 76.54 & 86.71 & 94.87 & 15.22 \\
MSHNet~\cite{liu2024infrared} & $\text{CVPR}_{24}$
& 76.20 & 86.49 & 95.14 & 17.42 \\
L2SKNet~\cite{L2SKNet} & $\text{TGRS}_{25}$
& 74.54 & 85.41 & 94.01 & 24.54 \\
HDNet~\cite{xu2025hdnet} & $\text{TGRS}_{25}$
& 75.76 & 86.21 & 95.54 & 16.53 \\
FGARNet~\cite{peng2026infrared} & $\text{TGRS}_{26}$
& 72.21 & 83.86 & 94.21 & 32.14 \\
DHiF~\cite{li2026dynamic} & $\text{TCSVT}_{26}$
& 75.25 & 85.88 & 94.74 & 17.24 \\
NS-FPN~\cite{yuan2026seeing} & $\text{CVPR}_{26}$
& 69.58 & 82.06 & 92.34& 21.03 \\
RPCANet++~\cite{wu2026rpcanet} & $\text{TPAMI}_{26}$
& 81.08 & 89.55 & 93.68 & 21.91 \\
\midrule
\rowcolor{blue!8}
IRST-Agent & Ours
& \textbf{84.02} & \textbf{91.32} & \textbf{97.40} & \textbf{8.37} \\
\bottomrule
\end{tabular}
\end{table}

\subsubsection{Quantitative Analysis}
We conduct a comprehensive quantitative analysis of IRST-Agent in terms of both detection and captioning performance.

\begin{figure}[]
\centering  
\subfloat[$P_d$]{\includegraphics[width=0.25\textwidth]{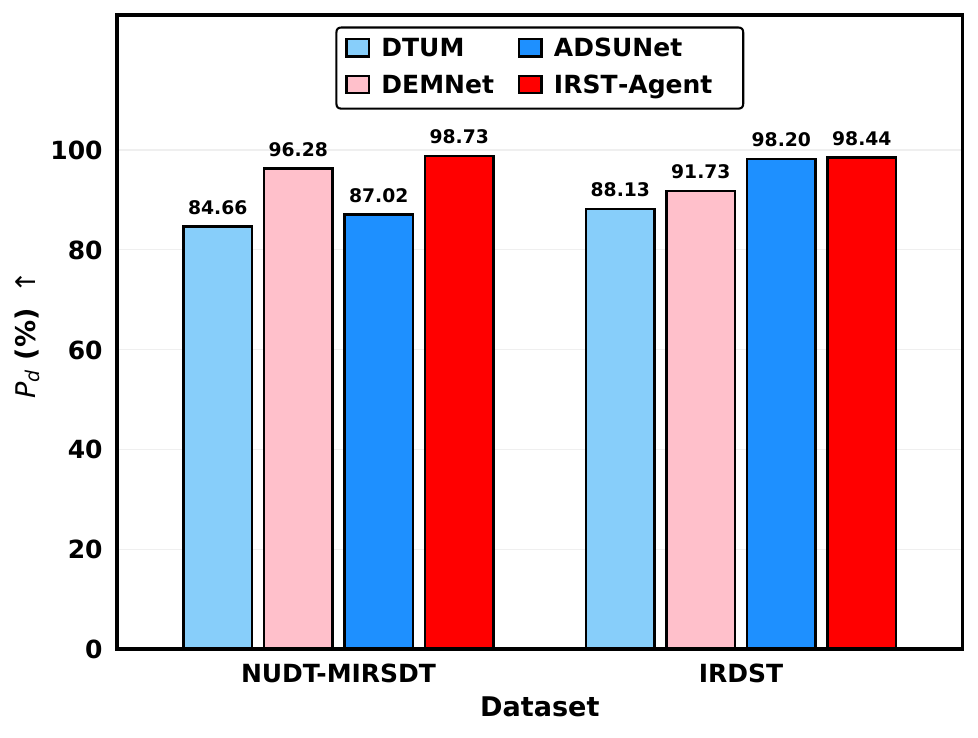}} 
\subfloat[$F_a$]{\includegraphics[width=0.25\textwidth]{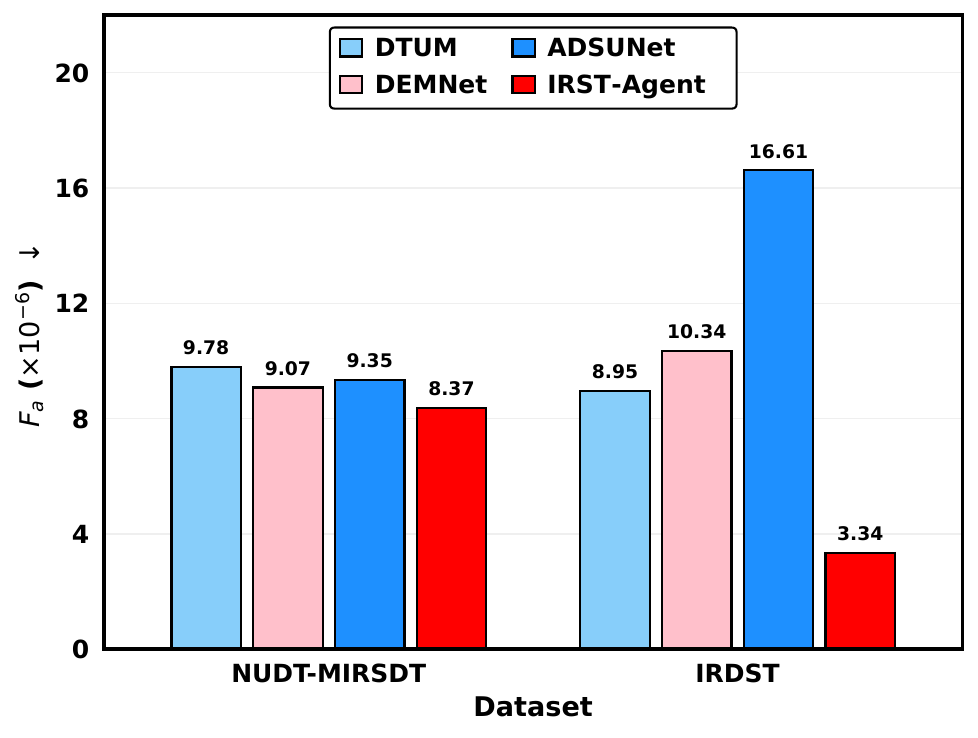}} 
\caption{Comparison of multi-frame infrared small target detection methods on NUDT-MIRSDT and IRDST datasets.}
\label{multi_framepdfa}
\end{figure}

First, the detection performance under the single-frame setting of IRST-Agent and the comparison methods on individual datasets and across all datasets is reported in Tables ~\ref{tab:segmentation_sources} and ~\ref{tab:segmentation_all}, respectively.
According to the results, the proposed agentic framework consistently achieves superior detection performance across different datasets in terms of both pixel-level delineation and target-level discrimination.
Such consistent advantages highlight the broad applicability and robustness of the proposed framework across diverse infrared observation scenarios.
Specifically, compared with the strongest baseline RPCANet++~\cite{wu2026rpcanet}, IRST-Agent reduces the overall false-alarm rate to less than half that of its counterpart while increasing the proportion of correctly detected targets by more than 3.5\%.
To further characterize the detection performance of infrared small targets across different operating thresholds, we plot the ROC curves of different methods on each dataset in Fig.~\ref{istd_roc}.
As can be observed, IRST-Agent attains higher detection probabilities at markedly lower false-alarm rates across all three datasets, demonstrating its superior target–background separability under varying decision thresholds.
Then, under the multi-frame setting, the performance comparison in terms of $P_d$ and $F_a$ is presented in Fig.~\ref{multi_framepdfa}.
We can observe from the results that IRST-Agent exhibits superior discriminative capability in multi-frame detection.
Notably, despite achieving a slightly higher $P_d$ than ADSUNet on the IRDST dataset, IRST-Agent outperforms it by a substantial margin in terms of false-alarm suppression.

Beyond visual perception, the captioning performance of different methods on the three single-frame datasets augmented with reference captions is reported in Table~\ref{tab:caption}.
The quantitative results reveal that IRST-Agent outperforms comparison methods across different evaluation metrics, demonstrating its superior capability in linguistically characterizing infrared small targets and their surrounding scene context.
In particular, IRST-Agent exhibits a clear advantage in CIDEr-D, suggesting its superior ability to accurately convey distinctive information about infrared small targets and their surroundings.
It is worth noting that, under identical training settings, the joint perception module achieves better captioning performance than Florence-2 fine-tuned solely on the captioning data.
This suggests that, within the proposed reciprocal multi-task learning scheme, the development of perceptual understanding in the detection branch also encourages the shared encoder to learn representations more conducive to language description.

\begin{table*}[]
\footnotesize
\renewcommand\arraystretch{1.1}
\setlength{\tabcolsep}{6.5pt}
\centering
\caption{Comparison of different methods in infrared small target captioning. Best results are highlighted in bold.}
\label{tab:caption}
\begin{tabular}{l|c|rrrrrrr}
\toprule
Method & Venue & BLEU-1 & BLEU-2 & BLEU-3 & BLEU-4 & METEOR & ROUGE-L & CIDEr-D \\
\midrule
Up-Down~\cite{anderson2018bottom}
& $\text{CVPR}_{18}$ & 0.6754 & 0.5477 & 0.4563 & 0.3766 & 0.3299 & 0.5557 & 0.6619 \\
AoANet~\cite{huang2019attention}
& $\text{ICCV}_{19}$ & 0.7587 & 0.6206 & 0.5112 & 0.4151 & 0.3440 & 0.6047 & 0.7148 \\
M$^2$~\cite{cornia2020meshed}
& $\text{CVPR}_{20}$ & 0.6751 & 0.5420 & 0.4555 & 0.3781 & 0.2792 & 0.5355 & 0.4444 \\
GIT-Base~\cite{wang2022git}
& $\text{TMLR}_{22}$ & 0.7626 & 0.6507 & 0.5559 & 0.4692 & 0.4135 & 0.6378 & 0.8598 \\
BLIP-Base~\cite{li2022blip}
& $\text{ICML}_{22}$ & 0.7835 & 0.6789 & 0.5883 & 0.5038 & 0.4361 & 0.6657 & 0.9506 \\
GRIT~\cite{nguyen2022grit}
& $\text{ECCV}_{22}$ & 0.8550 & 0.7486 & 0.6552 & 0.5653 & 0.4108 & 0.6944 & 1.6618 \\
ExpansionNet v2~\cite{hu2023exploiting}
& $\text{BigData}_{23}$ & 0.7671 & 0.6237 & 0.5060 & 0.4015 & 0.3273 & 0.5857 & 0.8097 \\
Florence-2~\cite{xiao2024florence}
& $\text{CVPR}_{24}$ & 0.8582 & 0.7567 & 0.6680 & 0.5797
& 0.4370 & 0.7088 & 2.1700 \\
SmolVLM~\cite{marafioti2025smolvlm}
& $\text{COLM}_{25}$ & 0.8406 & 0.7375 & 0.6538 & 0.5724 & 0.4251 & 0.6939 & 2.0064 \\
Qwen3-VL-2B~\cite{bai2025qwenvl}
& $\text{arXiv}_{25}$ &0.8583 &0.7572 &0.6703& 0.5828& 0.4303& 0.7002 &2.0343 \\
FastVLM~\cite{vasu2025fastvlm}
& $\text{CVPR}_{25}$ &0.8484&0.7403&0.6558&0.5784&0.4347&0.7019&2.1181\\
Sa2VA~\cite{yuan2026sa2va}
& $\text{TPAMI}_{26}$& 0.8574&	0.7506&	0.6626	&0.5776	&0.4205&	0.7004	&1.9286\\
\midrule
\rowcolor{blue!8}
IRST-Agent & Ours
& \textbf{0.8748} & \textbf{0.7799} & \textbf{0.6986}
& \textbf{0.6177} & \textbf{0.4576} & \textbf{0.7341} & \textbf{2.4121} \\
\bottomrule
\end{tabular}
\end{table*}

\begin{figure*}[]
\centering
\includegraphics[width=\textwidth]{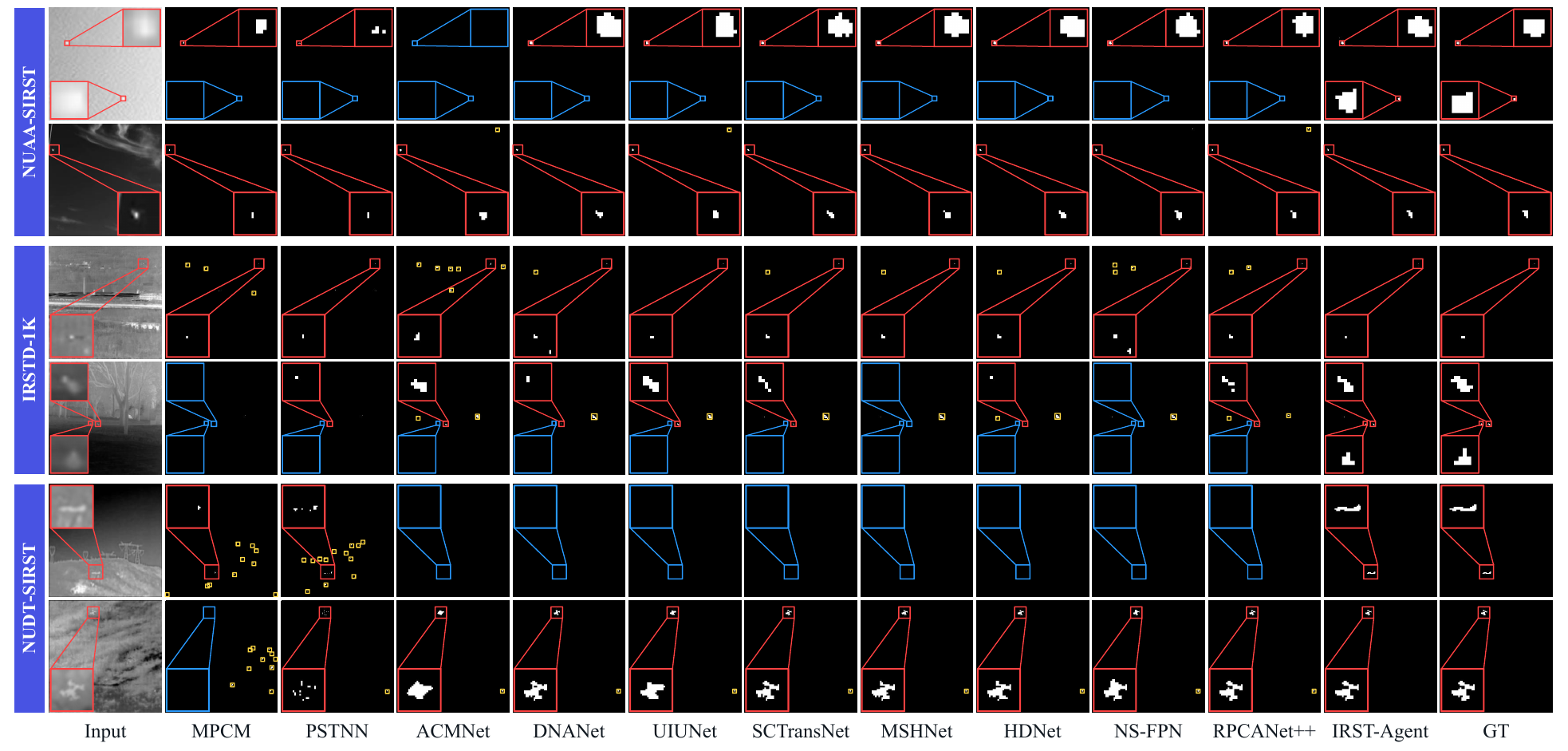}
\caption{Visual comparison of IRSTD results on the NUAA-SIRST, IRSTD-1K, and NUDT-SIRST datasets. Red, blue, and yellow boxes indicate correctly detected targets, missed targets, and false alarms, respectively. Magnified views of corresponding target regions are provided in the corner insets.}
\label{vis_mask} 
\end{figure*}

\subsubsection{Qualitative Analysis}
Beyond the quantitative evaluation of joint visual-linguistic perception, we conduct qualitative analyses of both detection and captioning results to more intuitively illustrate the effectiveness of IRST-Agent in providing reliable and informative observations of infrared scenes.

First, we visualize the detection results of different methods on the three single-frame datasets in Fig.~\ref{vis_mask}.
It can be observed that IRST-Agent accurately localizes small targets and faithfully delineates target morphology under diverse imaging conditions.
For instance, while most comparison methods fail to detect the aircraft amid clouds in the fifth row, IRST-Agent not only successfully detects it but also accurately characterizes its spatial structure.
Meanwhile, false alarms arising from complex background structures and target-like clutter can be effectively mitigated.

\begin{figure*}[]
\centering 
\includegraphics[width=\textwidth]{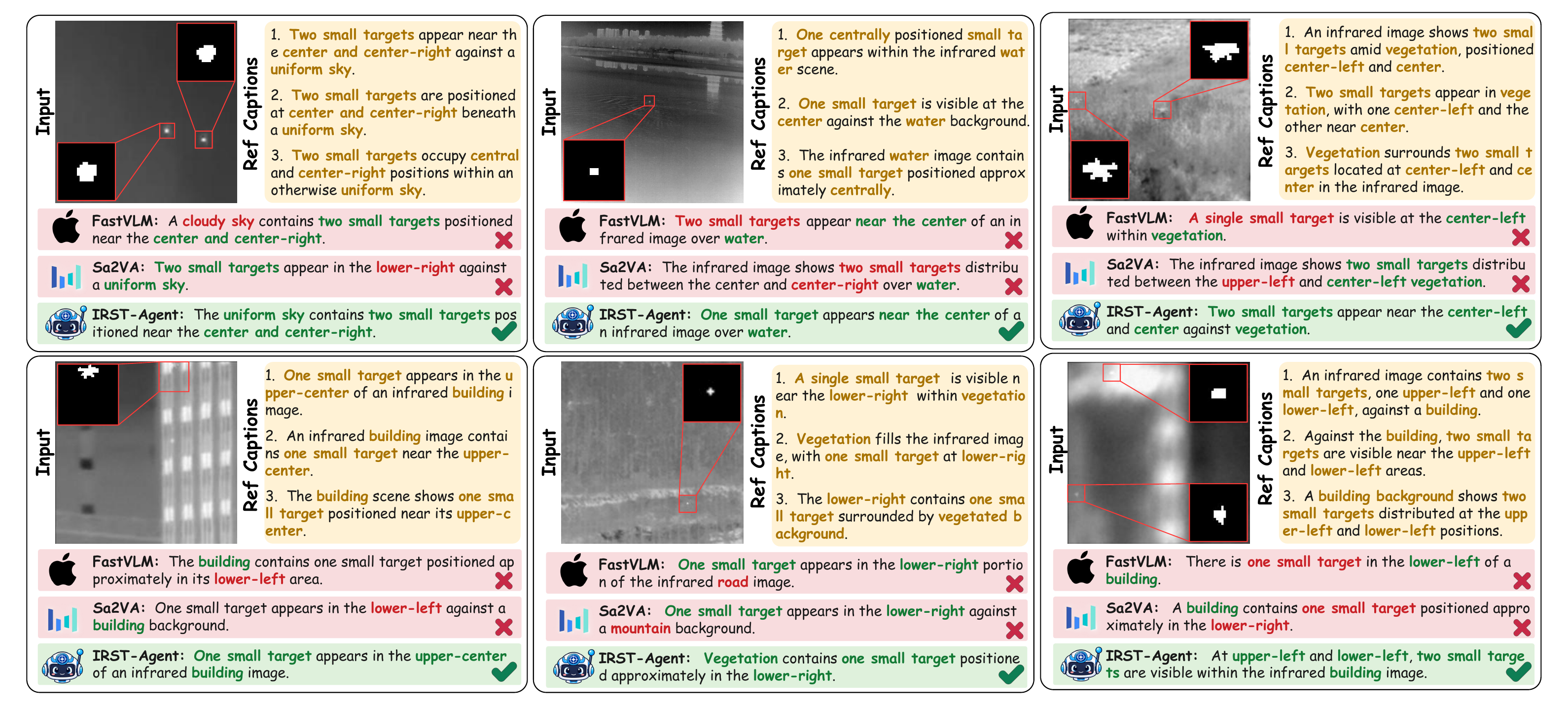}
\caption{Qualitative comparison of infrared image captioning results generated by different methods. Representative reference captions and magnified target regions are provided in the upper part of each example. Incorrect and correct key information is highlighted in red and green, respectively.}
\label{fig:caption_qualitative} \vspace{-0.2cm}
\end{figure*}

Then, we present a visual comparison of the captioning results obtained by different methods in Fig.~\ref{fig:caption_qualitative}.
According to the results, the comparison methods exhibit varying degrees of inaccuracy in describing the background context, spatial locations, and number of infrared small targets.
In contrast, the captions generated by IRST-Agent accurately reflect the target attributes and contextual information contained in the corresponding infrared images.
In the bottom-right image, comparison methods mischaracterize the number and locations of two inconspicuous targets situated in different regions of a challenging urban scene, whereas IRST-Agent accurately conveys their quantity and spatial distribution.

\subsection{Ablation Studies}
\subsubsection{Contribution of Each Component}
The joint perception module of IRST-Agent includes three key components: the reciprocal multi-task learning (RMTL) scheme, the context-guided perceptual enhancement (CGPE) module embedded therein, and the deformable spatio-temporal attention (DSTA) mechanism.
To evaluate the contribution of each component to the reliability and informativeness of visual-linguistic observations of infrared small targets, we conduct ablation studies on the NUAA-SIRST, IRSTD-1K, and NUDT-SIRST datasets.

We adopt the independently trained detection and captioning branches as the baseline and report the detection and captioning performance of different component configurations in Table~\ref{tab:ab}.
First, we can observe that merely adopting the proposed multi-task learning scheme without establishing task-level reciprocity through CGPE brings almost no performance improvement, although it alleviates the computational overhead associated with maintaining two separate task-specific encoders.
In contrast, the introduction of CGPE substantially improves joint perception performance in both detection and captioning tasks. In particular, the contextual cues from the captioning branch facilitate more reliable perceptual understanding of infrared small targets, leading to a pronounced reduction in the false-alarm rate.
Moreover, although DSTA enhances target–background discrimination through adaptive aggregation of discriminative information, the resulting performance gains remain limited by spatial–semantic inconsistency.
Finally, the integration of all three components yields the best overall perception performance.

\begin{table}[]
\footnotesize
\renewcommand\arraystretch{1.1}
\setlength{\tabcolsep}{4pt}
\centering
\caption{Ablation studies on the contributions of each component to reliable visual-linguistic perception. Best results are highlighted in bold.}
\begin{tabular}{c c c | c c c | c c}
\toprule
RMTL & CGPE & DSTA
& IoU $\uparrow$ & $P_d\uparrow$ & $F_a\downarrow$
& BLEU-4 $\uparrow$ & CIDEr-D $\uparrow$ \\
\midrule
\ding{56} & \ding{56} & \ding{56}
& 80.90 & 97.27 & 13.49 & 0.5797 & 2.1700 \\
\ding{52} & \ding{56} & \ding{56}
& 81.97 & 96.80 & 13.32 & 0.5890 & 2.2559 \\
\ding{52} & \ding{52} & \ding{56}
& 83.50 & 97.07 & \textbf{8.32} & 0.6113 & 2.3618 \\
\ding{52} & \ding{56} & \ding{52}
& 82.24 & 97.00 & 12.85 & 0.6099 & 2.3559 \\
\midrule
\rowcolor{blue!8}
\ding{52} & \ding{52} & \ding{52}
& \textbf{84.02} & \textbf{97.40} & 8.37
& \textbf{0.6177} & \textbf{2.4121} \\
\bottomrule
\end{tabular}
\label{tab:ab}
\end{table}

\begin{table}[]
\centering
\footnotesize
\renewcommand{\arraystretch}{1.1}
\setlength{\tabcolsep}{4pt}
\caption{Ablation studies on the impact of different shared encoder configurations on joint perception performance. The best results are highlighted in bold.}
\label{tab:conf_encoder}
\begin{tabular}{l|ccc|cc}
\toprule
\multirow{2}{*}{Backbone}
& \multicolumn{3}{c|}{Detection}
& \multicolumn{2}{c}{Captioning} \\ \cline{2-4} \cline{5-6}
& IoU $\uparrow$ & $P_d$ $\uparrow$ & $F_a$ $\downarrow$
& BLEU-4 $\uparrow$ & CIDEr-D $\uparrow$ \\
\midrule
BLIP-Base~\cite{li2022blip}
& 82.10 & 96.60 & 13.34 & 0.3756 & 0.6674 \\
FastVLM~\cite{vasu2025fastvlm}
& 79.75 & 95.27 & 21.93 & 0.4871 & 1.7178 \\
CLIP~\cite{radford2021learning}
& 82.35 & 96.87 & 13.01 & 0.5868 & 2.1748 \\
SAM 2~\cite{ravi2025sam}
& 81.59 & 96.40 & 16.35 & 0.5549 & 2.0185 \\ \midrule
\rowcolor{blue!8}
Florence-2 & \textbf{84.02} & \textbf{97.40} & \textbf{8.37}
& \textbf{0.6177} & \textbf{2.4121} \\
\bottomrule
\end{tabular}
\end{table}

\begin{figure*}[]
\centering 
\includegraphics[width=\textwidth]{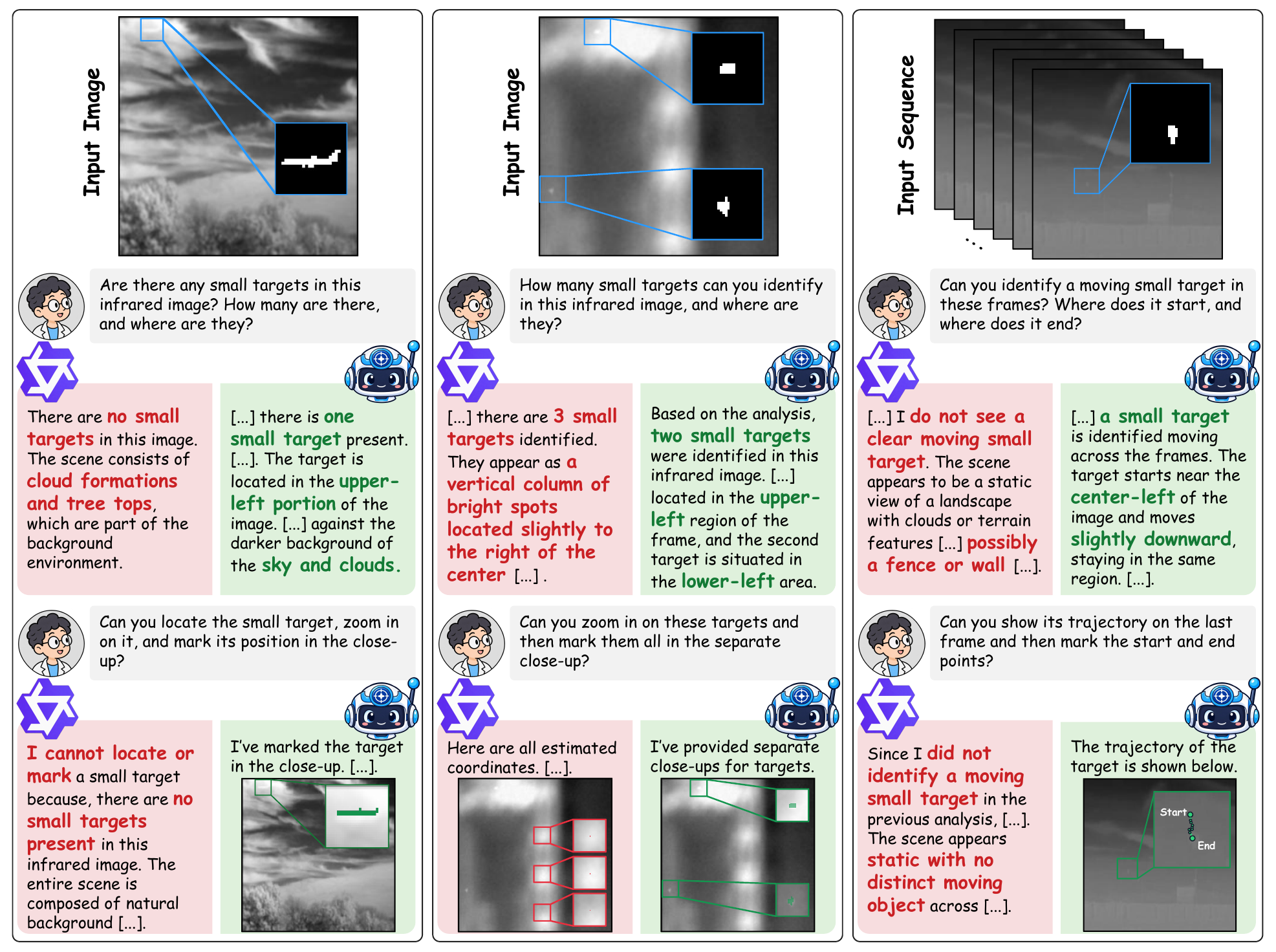}
\caption{Comparison of IRST-Agent and the general-purpose agent in representative scenarios of interactive target analysis. Incorrect and correct responses are highlighted in red and green, respectively.}
\label{fig:Interactive}
\end{figure*}

\subsubsection{Shared Encoder Configuration}
As a key consideration in the design of the joint perception module of IRST-Agent, the shared encoder is configured based on Florence-2-base to prioritize the demand for semantic abstraction in captioning.
To examine the effectiveness of this design choice, we evaluate the joint perception performance under alternative encoder configurations based on different pretrained models.

Specifically, we consider BLIP-Base~\cite{li2022blip}, FastVLM~\cite{vasu2025fastvlm}, SAM 2~\cite{ravi2025sam}, and CLIP ViT-B/16~\cite{radford2021learning} as alternative configurations to evaluate the detection and captioning performance of IRST-Agent on the NUAA-SIRST, IRSTD-1K, and NUDT-SIRST datasets.
For BLIP-Base and FastVLM, we replace all corresponding Florence-2-base components with their pretrained counterparts. For CLIP and SAM 2, we replace only the pretrained DaViT visual encoder.
The corresponding results are presented in Table~\ref{tab:conf_encoder}, and we can see that the adopted configuration achieves superior performance in both perception tasks compared with the alternative configurations.
Compared with the other generative vision-language models (BLIP-Base and FastVLM), Florence-2-base better accommodates the respective demands of detection and captioning for spatial representation and semantic abstraction, primarily benefiting from its multi-granularity visual-language pretraining.
Although alternative pretrained encoders oriented toward visual recognition tasks (CLIP and SAM 2) also yield competitive perception performance under the proposed reciprocal multi-task learning scheme, they still fall short of Florence-2-base in both tasks, further supporting the rationale behind our encoder configuration.


\subsubsection{Interactive Cognition with IRST-Agent}
To further demonstrate the effectiveness of the proposed agentic framework for interactive cognition of infrared small targets, we compare IRST-Agent and the general-purpose agent Qwen Chat, both powered by Qwen4~\cite{bai2023qwen}, in performing adaptive target analysis under diverse task requirements. Representative examples of interactive cognition are illustrated in Fig.~\ref{fig:Interactive}, covering target counting, spatial localization, close-up visualization, and motion trajectory analysis. As revealed by the results, perceptual errors made by the general-purpose agent tend to propagate into subsequent reasoning and action execution, compromising the reliability of successive interactions. In contrast, grounded in reliable and informative visual-linguistic observations from the joint perception module, IRST-Agent establishes a more reliable perception–reasoning–action process, thereby enabling effective interactive cognition of infrared small targets in response to diverse user instructions.

\section{Conclusion}\label{sec5}
In this paper, we have proposed IRST-Agent, an agentic framework that advances conventional visual perception of infrared small targets toward interactive cognition. Instead of adhering to a static output formulation, IRST-Agent can adaptively perform target analysis to accommodate diverse task requirements.
Specifically, we develop a reciprocal multi-task learning scheme to mitigate mutual interference arising from spatial–semantic inconsistency during the coordinated training of heterogeneous detection and captioning branches.
Moreover, a deformable spatio-temporal attention mechanism is introduced to further enhance target–background separability through adaptive aggregation of discriminative information.
Grounded in the acquired visual-linguistic observations, IRST-Agent effectively coordinates LLM-based planning and deterministic tool execution to realize task-adaptive interpretation and analysis of infrared small targets.
Extensive experiments on multiple IRSTD datasets, incorporating linguistic annotations established through the proposed structured reference generation strategy, demonstrate the superiority of IRST-Agent in joint visual-linguistic perception. Beyond the performance advantages, the established benchmark and the advancement of the IRSTD paradigm lay a valuable foundation for future research on infrared small target perception and cognition.

\bibliographystyle{IEEEtran}
\bibliography{Refs}

@article{zhao2022single,
  title={Single-frame infrared small-target detection: A survey},
  author={Zhao, Mingjing and Li, Wei and Li, Lu and Hu, Jin and Ma, Pengge and Tao, Ran},
  journal={IEEE Geoscience and Remote Sensing Magazine},
  volume={10},
  number={2},
  pages={87--119},
  year={2022},
  publisher={IEEE}
}

@article{kou2023infrared,
  title={Infrared small target segmentation networks: A survey},
  author={Kou, Renke and Wang, Chunping and Peng, Zhenming and Zhao, Zhihe and Chen, Yaohong and Han, Jinhui and Huang, Fuyu and Yu, Ying and Fu, Qiang},
  journal={Pattern Recognition},
  volume={143},
  pages={109788},
  year={2023},
  publisher={Elsevier}
}

@article{kumar2025small,
  title={Small and dim target detection in infrared imagery: A review, current techniques and future directions},
  author={Kumar, Nikhil and Singh, Pravendra},
  journal={Neurocomputing},
  volume={630},
  pages={129640},
  year={2025},
  publisher={Elsevier}
}

@article{liu2023infrared,
  title={Infrared small and dim target detection with transformer under complex backgrounds},
  author={Liu, Fangcen and Gao, Chenqiang and Chen, Fang and Meng, Deyu and Zuo, Wangmeng and Gao, Xinbo},
  journal={IEEE Transactions on Image Processing},
  volume={32},
  pages={5921--5932},
  year={2023},
  publisher={IEEE}
}

@inproceedings{liu2024infrared,
  title={Infrared small target detection with scale and location sensitivity},
  author={Liu, Qiankun and Liu, Rui and Zheng, Bolun and Wang, Hongkui and Fu, Ying},
  booktitle={Proceedings of the IEEE/CVF Conference on Computer Vision and Pattern Recognition},
  pages={17490--17499},
  year={2024}
}

@article{Tophat,
  title={Detection of dim targets in digital infrared imagery by morphological image processing},
  author={Rivest, Jean-Francois and Fortin, Roger},
  journal={Optical Engineering},
  volume={35},
  number={7},
  pages={1886--1893},
  year={1996},
  publisher={SPIE}
}

@article{MPCM,
  title={Multiscale patch-based contrast measure for small infrared target detection},
  author={Wei, Yantao and You, Xinge and Li, Hong},
  journal={Pattern Recognition},
  volume={58},
  pages={216--226},
  year={2016},
  publisher={Elsevier}
}

@article{MSLSTIPT,
  title={Infrared dim and small target detection via multiple subspace learning and spatial-temporal patch-tensor model},
  author={Sun, Yang and Yang, Jungang and An, Wei},
  journal={IEEE Transactions on Geoscience and Remote Sensing},
  volume={59},
  number={5},
  pages={3737--3752},
  year={2020},
  publisher={IEEE}
}

@inproceedings{ACMNet,
  title={Asymmetric contextual modulation for infrared small target detection},
  author={Dai, Yimian and Wu, Yiquan and Zhou, Fei and Barnard, Kobus},
  booktitle={Proceedings of the IEEE/CVF Winter Conference on Applications of Computer Vision},
  pages={950--959},
  year={2021}
}

@article{DNANet,
  title={Dense nested attention network for infrared small target detection},
  author={Li, Boyang and Xiao, Chao and Wang, Longguang and Wang, Yingqian and Lin, Zaiping and Li, Miao and An, Wei and Guo, Yulan},
  journal={IEEE Transactions on Image Processing},
  volume={32},
  pages={1745--1758},
  year={2022},
  publisher={IEEE}
}

@article{UIUNet,
  title={UIU-Net: U-Net in U-Net for infrared small object detection},
  author={Wu, Xin and Hong, Danfeng and Chanussot, Jocelyn},
  journal={IEEE Transactions on Image Processing},
  volume={32},
  pages={364--376},
  year={2022},
  publisher={IEEE}
}

@article{zhao2019object,
  title={Object detection with deep learning: A review},
  author={Zhao, Zhong-Qiu and Zheng, Peng and Xu, Shou-tao and Wu, Xindong},
  journal={IEEE Transactions on Neural Networks and Learning Systems},
  volume={30},
  number={11},
  pages={3212--3232},
  year={2019},
  publisher={IEEE}
}

@article{li2021survey,
  title={A survey of convolutional neural networks: analysis, applications, and prospects},
  author={Li, Zewen and Liu, Fan and Yang, Wenjie and Peng, Shouheng and Zhou, Jun},
  journal={IEEE Transactions on Neural Networks and Learning Systems},
  volume={33},
  number={12},
  pages={6999--7019},
  year={2021},
  publisher={IEEE}
}

@article{L2SKNet,
  title={Saliency at the helm: Steering infrared small target detection with learnable kernels},
  author={Wu, Fengyi and Liu, Anran and Zhang, Tianfang and Zhang, Luping and Luo, Junhai and Peng, Zhenming},
  journal={IEEE Transactions on Geoscience and Remote Sensing},
  year={2024},
  volume={63},
  pages={1-14},
  publisher={IEEE}
}

@article{fu2025unified,
  title={A Unified SAM-Guided Self-Prompt Learning Framework for Infrared Small Target Detection},
  author={Fu, Yimin and Lyu, Jialin and Ma, Peiyuan and Liu, Zhunga and Ng, Michael K},
  journal={IEEE Transactions on Geoscience and Remote Sensing},
  year={2025},
  publisher={IEEE}
}

@inproceedings{zhang2024irsam,
  title={IRSAM: Advancing segment anything model for infrared small target detection},
  author={Zhang, Mingjin and Wang, Yuchun and Guo, Jie and Li, Yunsong and Gao, Xinbo and Zhang, Jing},
  booktitle={Proceedings of the European Conference on Computer Vision},
  pages={233--249},
  year={2024},
  organization={Springer}
}

@inproceedings{zhang2025saist,
  title={SAIST: Segment Any Infrared Small Target Model Guided by Contrastive Language-Image Pretraining},
  author={Zhang, Mingjin and Li, Xiaolong and Gao, Fei and Guo, Jie and Gao, Xinbo and Zhang, Jing},
  booktitle={Proceedings of the IEEE/CVF Conference on Computer Vision and Pattern Recognition},
  pages={9549--9558},
  year={2025}
}

@article{wu2020fine,
  title={Fine-grained image captioning with global-local discriminative objective},
  author={Wu, Jie and Chen, Tianshui and Wu, Hefeng and Yang, Zhi and Luo, Guangchun and Lin, Liang},
  journal={IEEE Transactions on Multimedia},
  volume={23},
  pages={2413--2427},
  year={2020},
  publisher={IEEE}
}

@article{wang2022glcm,
  title={GLCM: Global--local captioning model for remote sensing image captioning},
  author={Wang, Qi and Huang, Wei and Zhang, Xueting and Li, Xuelong},
  journal={IEEE Transactions on Cybernetics},
  volume={53},
  number={11},
  pages={6910--6922},
  year={2022},
  publisher={IEEE}
}

@article{zhang2022adaptive,
  title={Adaptive semantic-enhanced transformer for image captioning},
  author={Zhang, Jing and Fang, Zhongjun and Sun, Han and Wang, Zhe},
  journal={IEEE Transactions on Neural Networks and Learning Systems},
  volume={35},
  number={2},
  pages={1785--1796},
  year={2022},
  publisher={IEEE}
}

@article{deng2018multiscale,
  title={A multiscale fuzzy metric for detecting small infrared targets against chaotic cloudy/sea-sky backgrounds},
  author={Deng, He and Sun, Xianping and Zhou, Xin},
  journal={IEEE Transactions on Cybernetics},
  volume={49},
  number={5},
  pages={1694--1707},
  year={2018},
  publisher={IEEE}
}

@article{wang2026towards,
  title={Towards top-down reasoning: An explainable multi-agent approach for visual question answering},
  author={Wang, Zeqing and Wan, Wentao and Lao, Qiqing and Chen, Runmeng and Lang, Minjie and Wang, Xiao and Gao, Feng and Wang, Keze and Lin, Liang},
  journal={IEEE Transactions on Multimedia},
  year={2026},
  publisher={IEEE}
}

@article{fu2025reason,
  title={Reason and discovery: A new paradigm for open set recognition},
  author={Fu, Yimin and Liu, Zhunga and Lyu, Jialin},
  journal={IEEE Transactions on Pattern Analysis and Machine Intelligence},
  year={2025},
  publisher={IEEE}
}

@inproceedings{zhao2024expel,
  title={Expel: Llm agents are experiential learners},
  author={Zhao, Andrew and Huang, Daniel and Xu, Quentin and Lin, Matthieu and Liu, Yong-Jin and Huang, Gao},
  booktitle={Proceedings of the AAAI Conference on Artificial Intelligence},
  volume={38},
  number={17},
  pages={19632--19642},
  year={2024}
}

@inproceedings{yu2025survey,
  title={A survey on trustworthy llm agents: Threats and countermeasures},
  author={Yu, Miao and Meng, Fanci and Zhou, Xinyun and Wang, Shilong and Mao, Junyuan and Pan, Linsey and Chen, Tianlong and Wang, Kun and Li, Xinfeng and Zhang, Yongfeng and others},
  booktitle={Proceedings of the 31st ACM SIGKDD Conference on Knowledge Discovery and Data Mining},
  pages={6216--6226},
  year={2025}
}

@article{chang2024survey,
  title={A survey on evaluation of large language models},
  author={Chang, Yupeng and Wang, Xu and Wang, Jindong and Wu, Yuan and Yang, Linyi and Zhu, Kaijie and Chen, Hao and Yi, Xiaoyuan and Wang, Cunxiang and Wang, Yidong and others},
  journal={ACM Transactions on Intelligent Systems and Technology},
  volume={15},
  number={3},
  pages={1--45},
  year={2024},
  publisher={ACM New York, NY}
}

@article{xi2025rise,
  title={The rise and potential of large language model based agents: A survey},
  author={Xi, Zhiheng and Chen, Wenxiang and Guo, Xin and He, Wei and Ding, Yiwen and Hong, Boyang and Zhang, Ming and Wang, Junzhe and Jin, Senjie and Zhou, Enyu and others},
  journal={Science China Information Sciences},
  volume={68},
  number={2},
  pages={121101},
  year={2025},
  publisher={Springer}
}

@article{brown2020language,
  title={Language models are few-shot learners},
  author={Brown, Tom and Mann, Benjamin and Ryder, Nick and Subbiah, Melanie and Kaplan, Jared D and Dhariwal, Prafulla and Neelakantan, Arvind and Shyam, Pranav and Sastry, Girish and Askell, Amanda and others},
  journal={Advances in neural information processing systems},
  volume={33},
  pages={1877--1901},
  year={2020}
}

@article{ouyang2022training,
  title={Training language models to follow instructions with human feedback},
  author={Ouyang, Long and Wu, Jeffrey and Jiang, Xu and Almeida, Diogo and Wainwright, Carroll and Mishkin, Pamela and Zhang, Chong and Agarwal, Sandhini and Slama, Katarina and Ray, Alex and others},
  journal={Advances in Neural Information Processing Systems},
  volume={35},
  pages={27730--27744},
  year={2022}
}

@article{yuan2024sctransnet,
  title={SCTransNet: Spatial-channel cross transformer network for infrared small target detection},
  author={Yuan, Shuai and Qin, Hanlin and Yan, Xiang and Akhtar, Naveed and Mian, Ajmal},
  journal={IEEE Transactions on Geoscience and Remote Sensing},
  volume={62},
  pages={1--15},
  year={2024},
  publisher={IEEE}
}

@article{xu2025hdnet,
  title={HDNet: A hybrid domain network with multiscale high-frequency information enhancement for infrared small-target detection},
  author={Xu, Mingzhu and Yu, Chenglong and Li, Zexuan and Tang, Haoyu and Hu, Yupeng and Nie, Liqiang},
  journal={IEEE Transactions on Geoscience and Remote Sensing},
  volume={63},
  pages={1--15},
  year={2025},
  publisher={IEEE}
}

@article{peng2026infrared,
  title={Infrared small target detection with frequency guidance and aliasing rectification},
  author={Peng, Sijia and Liao, Yanbin and Tong, Yunfei and Wang, Zhe and Yang, Hai},
  journal={IEEE Transactions on Geoscience and Remote Sensing},
  year={2026},
  publisher={IEEE}
}

@article{li2026dynamic,
  title={Dynamic high-frequency convolution for infrared small target detection},
  author={Li, Ruojing and Xiao, Chao and Yin, Qian and An, Wei and Chen, Nuo and Ying, Xinyi and Li, Miao and Wang, Yingqian},
  journal={IEEE Transactions on Circuits and Systems for Video Technology},
  year={2026},
  publisher={IEEE}
}

@inproceedings{yuan2026seeing,
  title={Seeing through the noise: Improving infrared small target detection and segmentation from noise suppression perspective},
  author={Yuan, Maoxun and Meng, Duanni and Xi, Ziteng and Zhao, Tianyi and Zhao, Shiji and Dai, Yimian and Wei, Xingxing},
  booktitle={Proceedings of the IEEE/CVF Conference on Computer Vision and Pattern Recognition},
  pages={27783--27792},
  year={2026}
}

@inproceedings{anderson2018bottom,
  title={Bottom-up and top-down attention for image captioning and visual question answering},
  author={Anderson, Peter and He, Xiaodong and Buehler, Chris and Teney, Damien and Johnson, Mark and Gould, Stephen and Zhang, Lei},
  booktitle={Proceedings of the IEEE/CVF Conference on Computer Vision and Pattern Recognition},
  pages={6077--6086},
  year={2018},
  organization={IEEE}
}

@inproceedings{hu2023exploiting,
  title={Exploiting multiple sequence lengths in fast end to end training for image captioning},
  author={Hu, Jia Cheng and Cavicchioli, Roberto and Capotondi, Alessandro},
  booktitle={Proceedings of the IEEE International Conference on Big Data},
  pages={2173--2182},
  year={2023},
  organization={IEEE}
}

@inproceedings{cornia2020meshed,
  title={Meshed-memory transformer for image captioning},
  author={Cornia, Marcella and Stefanini, Matteo and Baraldi, Lorenzo and Cucchiara, Rita},
  booktitle={Proceedings of the IEEE/CVF Conference on Computer Vision and Pattern Recognition},
  pages={10575--10584},
  year={2020},
  organization={IEEE}
}

@inproceedings{huang2019attention,
  title={Attention on attention for image captioning},
  author={Huang, Lun and Wang, Wenmin and Chen, Jie and Wei, Xiao-Yong},
  booktitle={Proceedings of the IEEE/CVF International Conference on Computer Vision},
  pages={4633--4642},
  year={2019},
  organization={IEEE}
}

@article{wang2022git,
    title={{GIT}: A generative image-to-text transformer for vision and language},
    author={Jianfeng Wang and Zhengyuan Yang and Xiaowei Hu and Linjie Li and Kevin Lin and Zhe Gan and Zicheng Liu and Ce Liu and Lijuan Wang},
    journal={Transactions on Machine Learning Research},
    issn={2835-8856},
    year={2022},
}

@inproceedings{li2022blip,
  title={Blip: Bootstrapping language-image pre-training for unified vision-language understanding and generation},
  author={Li, Junnan and Li, Dongxu and Xiong, Caiming and Hoi, Steven},
  booktitle={Proceedings of the International Conference on Machine Learning},
  pages={12888--12900},
  year={2022},
  organization={PMLR}
}

@inproceedings{nguyen2022grit,
  title={Grit: Faster and better image captioning transformer using dual visual features},
  author={Nguyen, Van-Quang and Suganuma, Masanori and Okatani, Takayuki},
  booktitle={Proceedings of the European Conference on Computer Vision},
  pages={167--184},
  year={2022},
  organization={Springer}
}

@inproceedings{xiao2024florence,
  title={Florence-2: Advancing a unified representation for a variety of vision tasks},
  author={Xiao, Bin and Wu, Haiping and Xu, Weijian and Dai, Xiyang and Hu, Houdong and Lu, Yumao and Zeng, Michael and Liu, Ce and Yuan, Lu},
  booktitle={Proceedings of the IEEE/CVF Conference on Computer Vision and Pattern Recognition},
  pages={4818--4829},
  year={2024},
  organization={IEEE}
}

@inproceedings{
    marafioti2025smolvlm,
    title={{SmolVLM}: Redefining small and efficient multimodal models},
    author={Andr{\'e}s Marafioti and Orr Zohar and Miquel Farr{\'e} and Merve Noyan and Elie Bakouch and Pedro Manuel Cuenca Jim{\'e}nez and Cyril Zakka and Loubna Ben Allal and Anton Lozhkov and Nouamane Tazi and Vaibhav Srivastav and Joshua Lochner and Hugo Larcher and Mathieu Morlon and Lewis Tunstall and Leandro Von Werra and Thomas Wolf},
    booktitle={Second Conference on Language Modeling},
    year={2025}
}

@article{TLLCM,
  title={A local contrast method for infrared small-target detection utilizing a tri-layer window},
  author={Han, Jinhui and Moradi, Saed and Faramarzi, Iman and Liu, Chengyin and Zhang, Honghui and Zhao, Qian},
  journal={IEEE Geoscience and Remote Sensing Letters},
  volume={17},
  number={10},
  pages={1822--1826},
  year={2019},
  publisher={IEEE}
}

@article{IPI,
  title={Infrared patch-image model for small target detection in a single image},
  author={Gao, Chenqiang and Meng, Deyu and Yang, Yi and Wang, Yongtao and Zhou, Xiaofang and Hauptmann, Alexander G},
  journal={IEEE Transactions on Image Processing},
  volume={22},
  number={12},
  pages={4996--5009},
  year={2013},
  publisher={IEEE}
}

@article{PSTNN,
  title={Infrared small target detection based on partial sum of the tensor nuclear norm},
  author={Zhang, Landan and Peng, Zhenming},
  journal={Remote sensing},
  volume={11},
  number={4},
  pages={382},
  year={2019},
  publisher={MDPI}
}

@article{LCM,
  title={A robust infrared small target detection algorithm based on human visual system},
  author={Han, Jinhui and Ma, Yong and Zhou, Bo and Fan, Fan and Liang, Kun and Fang, Yu},
  journal={IEEE Geoscience and Remote Sensing Letters},
  volume={11},
  number={12},
  pages={2168--2172},
  year={2014},
  publisher={IEEE}
}

@inproceedings{MaxMedian,
  title={Max-mean and max-median filters for detection of small targets},
  author={Deshpande, Suyog D and Er, Meng Hwa and Venkateswarlu, Ronda and Chan, Philip},
  booktitle={Signal and Data Processing of Small Targets 1999},
  volume={3809},
  pages={74--83},
  year={1999},
  organization={SPIE}
}

@inproceedings{ISNet,
  title={ISNet: Shape matters for infrared small target detection},
  author={Zhang, Mingjin and Zhang, Rui and Yang, Yuxiang and Bai, Haichen and Zhang, Jing and Guo, Jie},
  booktitle={Proceedings of the IEEE/CVF Conference on Computer Vision and Pattern Recognition},
  pages={867--876},
  year={2022},
  organization={IEEE}
}

@article{yan2023stdmanet,
  title={STDMANet: Spatio-temporal differential multiscale attention network for small moving infrared target detection},
  author={Yan, Puti and Hou, Runze and Duan, Xuguang and Yue, Chengfei and Wang, Xin and Cao, Xibin},
  journal={IEEE Transactions on Geoscience and Remote Sensing},
  volume={61},
  pages={1--16},
  year={2023},
  publisher={IEEE}
}

@article{duan2024triple,
  title={Triple-domain feature learning with frequency-aware memory enhancement for moving infrared small target detection},
  author={Duan, Weiwei and Ji, Luping and Chen, Shengjia and Zhu, Sicheng and Ye, Mao},
  journal={IEEE Transactions on Geoscience and Remote Sensing},
  volume={62},
  pages={1--14},
  year={2024},
  publisher={IEEE}
}

@article{li2023dtum,
  title={Direction-coded temporal U-shape module for multiframe infrared small target detection},
  author={Li, Ruojing and An, Wei and Xiao, Chao and Li, Boyang and Wang, Yingqian and Li, Miao and Guo, Yulan},
  journal={IEEE Transactions on Neural Networks and Learning Systems},
  volume={36},
  number={1},
  pages={555--568},
  year={2023},
  publisher={IEEE}
}

@article{ying2025RFR,
  title={Infrared small target detection in satellite videos: A new dataset and a novel recurrent feature refinement framework},
  author={Ying, Xinyi and Liu, Li and Lin, Zaiping and Shi, Yangsi and Wang, Yingqian and Li, Ruojing and Cao, Xu and Li, Boyang and Zhou, Shilin and An, Wei},
  journal={IEEE Transactions on Geoscience and Remote Sensing},
  volume={63},
  pages={1--18},
  year={2025},
  publisher={IEEE}
}

@article{shen2025lvnet,
  title={Low-level matters: An efficient hybrid architecture for robust multi-frame infrared small target detection},
  author={Shen, Zhihua and Chen, Siyang and Zhang, Tongsu and Wang, Han and Zhang, Zhixiang and Ji, Rui and Li, Xuyang and Zhang, Xiaohu and Yang, Xia},
  journal={IEEE Journal of Selected Topics in Applied Earth Observations and Remote Sensing},
  year={2025},
  publisher={IEEE}
}

@article{yuan2026sa2va,
  title={Sa2va: Marrying sam2 with mllm for dense grounded understanding of images and videos},
  author={Yuan, Haobo and Li, Xiangtai and Zhang, Tao and Sun, Yueyi and Huang, Zilong and Xu, Shilin and Ji, Shunping and Tong, Yunhai and Qi, Lu and Feng, Jiashi and others},
  journal={IEEE Transactions on Pattern Analysis and Machine Intelligence},
  year={2026},
  publisher={IEEE}
}

@inproceedings{vasu2025fastvlm,
  title={Fastvlm: Efficient vision encoding for vision language models},
  author={Vasu, Pavan Kumar Anasosalu and Faghri, Fartash and Li, Chun-Liang and Koc, Cem and True, Nate and Antony, Albert and Santhanam, Gokula and Gabriel, James and Grasch, Peter and Tuzel, Oncel and others},
  booktitle={Proceedings of the IEEE/CVF Conference on Computer Vision and Pattern Recognition},
  pages={19769--19780},
  year={2025}
}

@article{huang2024lmaformer,
  title={LMAFormer: Local motion aware transformer for small moving infrared target detection},
  author={Huang, Yuanxin and Zhi, Xiyang and Hu, Jianming and Yu, Lijian and Han, Qichao and Chen, Wenbin and Zhang, Wei},
  journal={IEEE Transactions on Geoscience and Remote Sensing},
  volume={62},
  pages={1--17},
  year={2024},
  publisher={IEEE}
}

@article{deng2026aligner,
  title={Learning global dynamic query for large--motion infrared small target detection},
  author={Deng, Chuiyi and Guo, Yanyin and Xu, Xiang and Zhao, Zhuoyi and Xia, Yixin and An, Runxuan and Li, Junwei and Plaza, Antonio},
  journal={IEEE Transactions on Geoscience and Remote Sensing},
  year={2026},
  publisher={IEEE}
}

@article{li2026probing,
  title={Probing deep into temporal profile makes the infrared small target detector much better},
  author={Li, Ruojing and An, Wei and Wang, Yingqian and Ying, Xinyi and Dai, Yimian and Wang, Longguang and Li, Miao and Guo, Yulan and Liu, Li},
  journal={IEEE Transactions on Pattern Analysis and Machine Intelligence},
  year={2026},
  publisher={IEEE}
}

@article{bai2025qwenvl,
  title={Qwen3-vl technical report},
  author={Bai, Shuai and Cai, Yuxuan and Chen, Ruizhe and Chen, Keqin and Chen, Xionghui and Cheng, Zesen and Deng, Lianghao and Ding, Wei and Gao, Chang and Ge, Chunjiang and others},
  journal={arXiv preprint arXiv:2511.21631},
  year={2025}
}

@inproceedings{fang2026spatio,
  title={Spatio-temporal context learning with temporal difference convolution for moving infrared small target detection},
  author={Fang, Houzhang and Guo, Shukai and Chen, Qiuhuan and Chang, Yi and Yan, Luxin},
  booktitle={Proceedings of the AAAI Conference on Artificial Intelligence},
  volume={40},
  number={5},
  pages={3840--3848},
  year={2026}
}

@inproceedings{zhang2025mocid,
  title={MOCID: Motion context and displacement information learning for moving infrared small target detection},
  author={Zhang, Mingjin and Ouyang, Yuanjun and Gao, Fei and Guo, Jie and Zhang, Qiming and Zhang, Jing},
  booktitle={Proceedings of the AAAI Conference on Artificial Intelligence},
  volume={39},
  number={10},
  pages={10022--10030},
  year={2025}
}

@article{liu2024change,
  title={Change-agent: Toward interactive comprehensive remote sensing change interpretation and analysis},
  author={Liu, Chenyang and Chen, Keyan and Zhang, Haotian and Qi, Zipeng and Zou, Zhengxia and Shi, Zhenwei},
  journal={IEEE Transactions on Geoscience and Remote Sensing},
  volume={62},
  pages={1--16},
  year={2024},
  publisher={IEEE}
}

@article{sapkota2025ai,
  title={Ai agents vs. agentic ai: A conceptual taxonomy, applications and challenges},
  author={Sapkota, Ranjan and Roumeliotis, Konstantinos I and Karkee, Manoj},
  journal={Information Fusion},
  pages={103599},
  year={2025},
  publisher={Elsevier}
}

@article{talemi2026agentic,
  title={Agentic ai in remote sensing: Foundations, taxonomy, and emerging systems},
  author={Talemi, Niloufar Alipour and Boone, Julia and Afghah, Fatemeh},
  journal={arXiv preprint arXiv:2601.01891},
  year={2026}
}

@inproceedings{guo2024remote,
  title={Remote sensing chatgpt: Solving remote sensing tasks with chatgpt and visual models},
  author={Guo, Haonan and Su, Xin and Wu, Chen and Du, Bo and Zhang, Liangpei and Li, Deren},
  booktitle={IEEE International Geoscience and Remote Sensing Symposium},
  pages={11474--11478},
  year={2024},
  organization={IEEE}
}

@article{liu2025rescueadi,
  title={RescueADI: Adaptive disaster interpretation in remote sensing images with autonomous agents},
  author={Liu, Zhuoran and Zhao, Danpei and Yuan, Bo and Jiang, Zhiguo},
  journal={IEEE Transactions on Geoscience and Remote Sensing},
  volume={63},
  pages={1--14},
  year={2025},
  publisher={IEEE}
}

@article{xiao2025llm,
  title={LLM agent framework for intelligent change analysis in urban environment using remote sensing imagery},
  author={Xiao, Zixuan and Ma, Jun},
  journal={Automation in Construction},
  volume={177},
  pages={106341},
  year={2025},
  publisher={Elsevier}
}

@article{hu2026ringmo,
  title={RingMo-Agent: A unified remote sensing foundation model for multi-platform and multi-modal reasoning},
  author={Hu, Huiyang and Wang, Peijin and Feng, Yingchao and Wei, Kaiwen and Yin, Wenxin and Diao, Wenhui and Wang, Mengyu and Bi, Hanbo and Kang, Kaiyue and Ling, Tong and others},
  journal={IEEE Transactions on Pattern Analysis and Machine Intelligence},
  year={2026},
  publisher={IEEE}
}

@inproceedings{yehudai2025survey,
  title={A Survey on Evaluation of LLM-based Agents},
  author={Yehudai, Asaf and Eden, Lilach and Li, Alan and Uziel, Guy and Zhao, Yilun and Bar-Haim, Roy and Cohan, Arman and Shmueli-Scheuer, Michal},
  booktitle={Findings of the Association for Computational Linguistics: ACL 2026},
  pages={26690--26714},
  year={2026}
}

@article{wu2026rpcanet,
  title={RPCANet$^{++}$: Deep Interpretable Robust PCA for Sparse Object Segmentation},
  author={Wu, Fengyi and Dai, Yimian and Zhang, Tianfang and Ding, Yixuan and Yang, Jian and Cheng, Ming-Ming and Peng, Zhenming},
  journal={IEEE Transactions on Pattern Analysis and Machine Intelligence},
  year={2026},
  publisher={IEEE}
}

@article{schick2023toolformer,
  title={Toolformer: Language models can teach themselves to use tools},
  author={Schick, Timo and Dwivedi-Yu, Jane and Dess{\`\i}, Roberto and Raileanu, Roberta and Lomeli, Maria and Hambro, Eric and Zettlemoyer, Luke and Cancedda, Nicola and Scialom, Thomas},
  journal={Advances in Neural Information Processing Systems},
  volume={36},
  pages={68539--68551},
  year={2023}
}

@article{qian2026toolrl,
  title={Toolrl: Reward is all tool learning needs},
  author={Qian, Cheng and Acikgoz, Emre Can and He, Qi and Wang, Hongru and Chen, Xiusi and Hakkani-Tur, Dilek and Tur, Gokhan and Ji, Heng},
  journal={Advances in Neural Information Processing Systems},
  volume={38},
  pages={105523--105553},
  year={2026}
}

@inproceedings{qin2024toolllm,
  title={Toolllm: Facilitating large language models to master 16000+ real-world apis},
  author={Qin, Yujia and Liang, Shihao and Ye, Yining and Zhu, Kunlun and Yan, Lan and Lu, Yaxi and Lin, Yankai and Cong, Xin and Tang, Xiangru and Qian, Bill and others},
  booktitle={International Conference on Learning Representations},
  volume={2024},
  pages={9695--9717},
  year={2024}
}

@article{sun2023receptive,
  title={Receptive-field and direction induced attention network for infrared dim small target detection with a large-scale dataset IRDST},
  author={Sun, Heng and Bai, Junxiang and Yang, Fan and Bai, Xiangzhi},
  journal={IEEE Transactions on Geoscience and Remote Sensing},
  volume={61},
  pages={1--13},
  year={2023},
  publisher={IEEE}
}

@inproceedings{ying2023mapping,
  title={Mapping degeneration meets label evolution: Learning infrared small target detection with single point supervision},
  author={Ying, Xinyi and Liu, Li and Wang, Yingqian and Li, Ruojing and Chen, Nuo and Lin, Zaiping and Sheng, Weidong and Zhou, Shilin},
  booktitle={Proceedings of the IEEE/CVF Conference on Computer Vision and Pattern Recognition},
  pages={15528--15538},
  year={2023},
  organization={IEEE}
}

@inproceedings{papineni2002bleu,
  title={Bleu: a method for automatic evaluation of machine translation},
  author={Papineni, Kishore and Roukos, Salim and Ward, Todd and Zhu, Wei-Jing},
  booktitle={Proceedings of the 40th Annual Meeting of the Association for Computational Linguistics},
  pages={311--318},
  year={2002}
}

@inproceedings{lavie2007meteor,
  title={METEOR: An automatic metric for MT evaluation with high levels of correlation with human judgments},
  author={Lavie, Alon and Agarwal, Abhaya},
  booktitle={Proceedings of the Second Workshop on Statistical Machine Translation},
  pages={228--231},
  year={2007}
}

@inproceedings{lin2004rouge,
  title={Rouge: A package for automatic evaluation of summaries},
  author={Lin, Chin-Yew},
  booktitle={Text Summarization Branches Out},
  pages={74--81},
  year={2004}
}

@inproceedings{vedantam2015cider,
  title={Cider: Consensus-based image description evaluation},
  author={Vedantam, Ramakrishna and Lawrence Zitnick, C and Parikh, Devi},
  booktitle={Proceedings of the IEEE Conference on Computer Vision and Pattern Recognition},
  pages={4566--4575},
  year={2015}
}

@article{zhang2026adsunet,
    title = {ADSUNet: Accumulation-difference-based Siamese U-Net for inter-frame infrared dim and small target detection},
    journal = {Pattern Recognition},
    volume = {169},
    pages = {111942},
    year = {2026},
    issn = {0031-3203},
    author = {Liuwei Zhang and Yuyang Xi and Zhipeng Wang and Wang Zhang and Fanjiao Tan and Qingyu Hou},
}

@Article{he2025demnet,
    author = {He, Feng and Zhang, Qiran and Li, Yichuan and Wang, Tianci},
    title = {DEMNet: Dual Encoder–Decoder Multi-Frame Infrared Small Target Detection Network with Motion Encoding},
    journal = {Remote Sensing},
    volume = {17},
    year = {2025},
    number = {17},
    issn = {2072-4292},
}

@inproceedings{ravi2025sam,
  title={Sam 2: Segment anything in images and videos},
  author={Ravi, Nikhila and Gabeur, Valentin and Hu, Yuan-Ting and Hu, Ronghang and Ryali, Chaitanya and Ma, Tengyu and Khedr, Haitham and R{\"a}dle, Roman and Rolland, Chloe and Gustafson, Laura and others},
  booktitle={International Conference on Learning Representations},
  volume={2025},
  pages={28085--28128},
  year={2025}
}

@inproceedings{radford2021learning,
  title={Learning transferable visual models from natural language supervision},
  author={Radford, Alec and Kim, Jong Wook and Hallacy, Chris and Ramesh, Aditya and Goh, Gabriel and Agarwal, Sandhini and Sastry, Girish and Askell, Amanda and Mishkin, Pamela and Clark, Jack and others},
  booktitle={Proceedings of the International Conference on Machine Learning},
  pages={8748--8763},
  year={2021}
}

@article{bai2023qwen,
  title={Qwen technical report},
  author={Bai, Jinze and Bai, Shuai and Chu, Yunfei and Cui, Zeyu and Dang, Kai and Deng, Xiaodong and Fan, Yang and Ge, Wenbin and Han, Yu and Huang, Fei and others},
  journal={arXiv preprint arXiv:2309.16609},
  year={2023}
}

\end{document}


\title{Supplementary Material for \\ IRST-Agent: From Visual Perception to Interactive Cognition of Infrared Small Targets} 

\author{Yimin Fu\textsuperscript{$\dagger$}, Songbo Wang\textsuperscript{$\dagger$}, Baicheng Pan, Shangke Ouyang, Zhunga Liu, Michael K. Ng
\thanks{
\textit{(Corresponding authors: Michael K. Ng; Zhunga Liu.)}

Yimin Fu, Baicheng Pan, Shangke Ouyang, and Michael K. Ng are with the Department of Mathematics, Hong Kong Baptist University, Hong Kong, China (e-mail: fuyimin@hkbu.edu.hk; baichengpan@life.hkbu.edu.hk; 25480081@life.hkbu.edu.hk; michael-ng@hkbu.edu.hk).

Songbo Wang and Zhunga Liu are with the School of Automation, Northwestern Polytechnical University, Xi'an, 710072, China (e-mail: wangsongbo@mail.nwpu.edu.cn; liuzhunga@nwpu.edu.cn).

$\dagger$ The first two authors contributed equally to this work. 
}}

\markboth{Supplementary Material}%
{Shell \MakeLowercase{\textit{et al.}}: A Sample Article Using IEEEtran.cls for IEEE Journals}
\maketitle

\section{Additional Experimental Details}
\subsection{Dataset Preparation}
In our experiments, we employ five IRSTD datasets for target detection, among which the three single-frame datasets (NUAA-SIRST~\cite{ACMNet}, IRSTD-1K~\cite{ISNet}, and NUDT-SIRST~\cite{DNANet}) are further augmented with linguistic annotations.

For the detection task, we follow the experimental protocol in \cite{ying2023mapping} under the single-frame setting, where training is conducted on the combined training sets of the three datasets and performance is evaluated on their respective test sets. Under the multi-frame setting, MIRSDT and the IRDST subset are partitioned into training and test sets comprising 84/36 and 41/17 sequences, respectively.

For the captioning task, to address the lack of linguistic annotations in existing IRSTD datasets, we augment the pixel-level annotations of each image in the three single-frame datasets with five reference captions through a structured reference generation strategy using GPT-5.6 Sol. Each caption specifies the number and approximate locations of the targets and describes the visible background context. All generated captions are manually verified to ensure consistency with the corresponding infrared images and target annotations.
The reference caption generation procedure is outlined in Algorithm~\ref{alg:caption_generation}.

\begin{algorithm}[t]
\caption{Structured Reference Generation}
\label{alg:caption_generation}
\KwIn{Infrared input $I$, ground-truth mask $m$,
background vocabulary $\mathcal{Y}_{\mathrm{bg}}$}
\KwOut{Candidate reference captions $\mathbf{c}$}
Extract and filter 8-connected foreground components from $m$\;
Derive the target count and coarse location labels by counting
the retained components and mapping their centroids onto
a $3\times3$ image grid\;
Construct structured target annotations $\eta$\;
Overlay $m$ on $I$ to obtain $\tilde{I}$\;
Prompt the LLM with $I$, $\tilde{I}$, $\eta$, and 
$\mathcal{Y}_{\mathrm{bg}}$ to jointly generate visually 
grounded background labels and five captions consistent 
with $\eta$\;
Verify the caption count and the membership of background
labels in $\mathcal{Y}_{\mathrm{bg}}$\;
Flag duplicate captions and violations of lexical and length
constraints for manual review\;
\Return{$\mathbf{c}$}\;
\end{algorithm}

\subsection{Evaluation Metrics}
The metrics adopted to evaluate the joint visual-linguistic perception capabilities of IRST-Agent are detailed below.

For the detection task, the following metrics are employed to quantify performance at both the pixel and target levels:
\begin{itemize}
\item \textbf{Intersection over union (IoU)} measures the intersection-to-union ratio of the foreground regions in the predicted and ground-truth masks.
\item \textbf{F-measure ($F_1$)} is defined as the harmonic mean of pixel-level precision and recall.
\item \textbf{Probability of detection ($P_d$)} measures the proportion of successfully detected targets with a centroid matching distance of less than three pixels.
\item \textbf{False-alarm rate ($F_a$)} indicates the proportion of image pixels occupied by falsely detected targets.
\end{itemize}

For the captioning task, the following metrics are employed to assess the semantic agreement between the generated caption for each test image and the reference captions:
\begin{itemize}
\item \textbf{BLEU-1 to BLEU-4}~\cite{papineni2002bleu} quantify the overlap between generated and reference captions based on modified $n$-gram precision $(n=1,\ldots,4)$.
\item \textbf{METEOR}~\cite{lavie2007meteor} measures caption similarity by jointly considering word-level precision and recall.
\item \textbf{ROUGE-L}~\cite{lin2004rouge} quantifies textual similarity based on the longest common subsequence.
\item \textbf{CIDEr-D}~\cite{vedantam2015cider} evaluates consensus with reference captions through weighted $n$-gram matching.
\end{itemize}

\subsection{General Implementation}
In our experiments, we adopt the DaViT visual encoder of the pretrained Florence-2-base as the shared backbone and inherit its remaining components to construct the captioning branch.
The detection branch employs a five-stage hierarchical decoder to progressively recover spatial resolution through cross-scale feature fusion.
The joint perception module is optimized using AdamW with a batch size of 8 for 300 and 50 epochs under the single-frame and multi-frame settings, respectively.
All pretrained components inherited from Florence-2-base are fine-tuned via LoRA, except for the tokenizer, which is kept frozen, while the remaining network components are trained from scratch, both with an initial learning rate of $10^{-4}$.
We adopt a cosine learning rate schedule with a warm-up over the first 5\% of optimization steps. Under the multi-frame setting, each input consists of 10 consecutive frames, with the last frame serving as the reference frame for target mask prediction.
All experiments are conducted within the PyTorch framework with NVIDIA RTX 4090 GPU support.

\bibliographystyle{IEEEtran}
\bibliography{Refs}